\documentclass[twocolumn,letterpaper]{./style/IEEEAerospaceCLS}  % only supports two-column, letterpaper format

\newcommand{\video}[0]{\url{https://youtu.be/ESYvEfVGjsg}}

\usepackage{cite}
\usepackage{amsmath,amssymb,amsfonts}
\usepackage{algorithmic}
\usepackage[pdftex]{graphicx} % pdftex option added by Freek
\usepackage{textcomp} % The package supports the Text Companion fonts
\usepackage{xcolor}
\def\BibTeX{{\rm B\kern-.05em{\sc i\kern-.025em b}\kern-.08em
    T\kern-.1667em\lower.7ex\hbox{E}\kern-.125emX}}

\usepackage[colorlinks=true, urlcolor=blue, linkcolor=black, citecolor=black]{hyperref} % ED 2025 added for web links

\usepackage{cleveref}
\Crefname{equation}{Eq.}{Eqs.} % Ensure abbreviation used for capital version also.
\Crefname{figure}{Fig.}{Figs.}

\graphicspath{{images-src/}{images-bin/}} % Read from both source and compiled image directories. 

\definecolor{dlrprim1}{HTML}{000000} 
\definecolor{dlrprim2}{HTML}{666666} 
\definecolor{dlrprim3}{HTML}{b9cad2}
\definecolor{dlrprim4}{HTML}{ffffff} 

\definecolor{dlrblue1}{HTML}{00658b} 
\definecolor{dlrblue2}{HTML}{3b98cb}
\definecolor{dlrblue3}{HTML}{6cb9dc}
\definecolor{dlrblue4}{HTML}{a7d3ec}
\definecolor{dlrblue5}{HTML}{d1e8fa}

\definecolor{dlryellow1}{HTML}{d2ae3d}  
\definecolor{dlryellow2}{HTML}{f2cd51} 
\definecolor{dlryellow3}{HTML}{f8de53}
\definecolor{dlryellow3}{HTML}{fcea7a}
\definecolor{dlryellow3}{HTML}{fff8be}

\definecolor{dlrgreen1}{HTML}{82a043} 
\definecolor{dlrgreen2}{HTML}{a6bf51}
\definecolor{dlrgreen3}{HTML}{cad55c}
\definecolor{dlrgreen4}{HTML}{d9df78}
\definecolor{dlrgreen5}{HTML}{e6eaaf}

\definecolor{dlrgray1}{HTML}{666666} 
\definecolor{dlrgray2}{HTML}{868585}
\definecolor{dlrgray3}{HTML}{b1b1b1}
\definecolor{dlrgray4}{HTML}{cfcfcf}
\definecolor{dlrgray5}{HTML}{ebebeb}

\usepackage[textsize=scriptsize]{todonotes} 
\usepackage{bm}

\usepackage{footmisc} % Ermöglicht den \footref Befehl

\graphicspath{{images-src/}{images-bin/}}

\usepackage{amsmath}
\DeclareMathOperator*{\argmin}{arg\,min} % \ pigments sorgt für einen kleinen Abstand

\usepackage{siunitx}[=v2]
\DeclareSIUnit\year{yrs.}

\usepackage[acronym]{glossaries}
\glsdisablehyper
\newacronym{oru}{ORU}{Orbital Replacement Unit}
\newacronym{oos-sim}{OOS-SIM}{On-Orbit Servicing Simulator}
\newacronym{sc}{SC}{Shared Control}
\newacronym{lqt}{LQT}{Linear Quadratic Tracking}
\newacronym{vf}{VF}{Virtual Fixture}
\newacronym{ff}{FF}{Force Feedback}
\newacronym{can}{CAN}{Controller Area Network}
\newacronym[longplural={degrees of freedom}]{dof}{DoF}{degree of freedom}
\newacronym{iss}{ISS}{International Space Station}
\newacronym{isam}{ISAM}{In-Space Servicing, Assembly, Manufacturing}
\newacronym{tdpa}{TDPA}{Time Domain Passivity Approach}
\newacronym{og}{OG}{Operational Grant}

\usepackage[]{graphicx}    % We use this package in this document
\newcommand{\ignore}[1]{}  % {} empty inside = %% comment
\begin{document}
\title{A Shared Control Architecture for In-Space Satellite Servicing}

\author{%
Maximilian Mühlbauer,
Michael Panzirsch,
Bernhard Brunner,
Roberto Lampariello,\\
Benedikt Pleintinger,
Thomas Hulin,
Freek Stulp,
Alin Albu-Schäffer,
João Silvério\\
Institute of Robotics and Mechatronics\\
German Aerospace Center (DLR)\\
82234 Wessling, Germany\\
maximilian.muehlbauer@dlr.de
%%%% IMPORTANT: Use the correct copyright information--IEEE, Crown, or U.S. government. %%%%%
\thanks{\footnotesize 979-8-3195-1048-8/27/$\$31.00$ \copyright2027 IEEE}              % This creates the copyright info that is the correct 2027 data.
%\thanks{{U.S. Government work not protected by U.S. copyright}}         % Use this copyright notice only if you are employed by the U.S. Government.
%\thanks{{979-8-3195-1048-8/27/$\$31.00$ \copyright2027 Crown}}          % Use this copyright notice only if you are employed by a crown government (e.g., Canada, UK, Australia).
%\thanks{{979-8-3195-1048-8/27/$\$31.00$ \copyright2027 European Union}}    % Use this copyright notice is you are employed by the European Union.
}

\maketitle

\thispagestyle{plain}
\pagestyle{plain}

\maketitle

\thispagestyle{plain}
\pagestyle{plain}

\begin{abstract}
Recent developments in modular satellites enable the vision of robotic servicing of satellites for life extension or to add novel capabilities. Challenging environmental conditions, however, render perception and control in outer space difficult and can potentially lead to failure. We therefore suggest a different approach to robotic servicing: instead of trying to automate whole procedures, we intend to keep the human in the loop throughout the most challenging manipulation phases. Leveraging transparent and stable teleoperation controllers and modern Shared Control methods, we create a holistic framework that provides force cues to a human operator from the remote environment and an augmentation using Virtual Fixtures. These supportive fixtures can be created from few perceived or demonstrated points, corrected and improved on- or offline by the human operator and finally be used either in direct teleoperation or executed autonomously on the servicing robot.

In our work, we consider the manipulation phase once the client satellite has been successfully docked to the Servicer. In this phase, as part of a life extension or servicing mission, an \gls{oru} is to be assembled to the client satellite. Based on via points selected from the current end effector location, \gls{oru} location, and the placement location on the target satellite, a Virtual Fixture is created to help the human operator to perform the manipulation. The manipulation is first performed without time delay, simulating an adaptation on Earth / in simulation, thus the operator can adapt the fixture to avoid potential collisions and optimize the manipulation. The optimized fixture is then sent to the real robot, where the full operation is performed with simulated time delay of \SI{622 \pm 11.5}{\milli\second}, as expected during a real satellite servicing mission.

Our proposed framework is implemented using a torque-sensitive impedance-controlled servicer robot on the \gls{oos-sim} testbed at the German Aerospace Center (DLR) coupled with a haptic input device for the human operator. We evaluate our approach on the use case of assembling an \gls{oru} from the servicer satellite to the client satellite. Using the iBOSS iSSI interface, this \gls{oru} is mechanically and electrically coupled to either the servicer, the end effector of the servicer robot or the satellite, allowing for the exchange of power and data.
\end{abstract}

\tableofcontents

%%%%%%%%%%%%%%%%%%%%%%%%%%%%%%%%%%%%%%
\section{Introduction}
\label{sec:intro}
%%%%%%%%%%%%%%%%%%%%%%%%%%%%%%%%%%%%%%
\begin{figure}
\centering
\includegraphics[width=\linewidth,page=1,trim={120 0 180 40},clip]{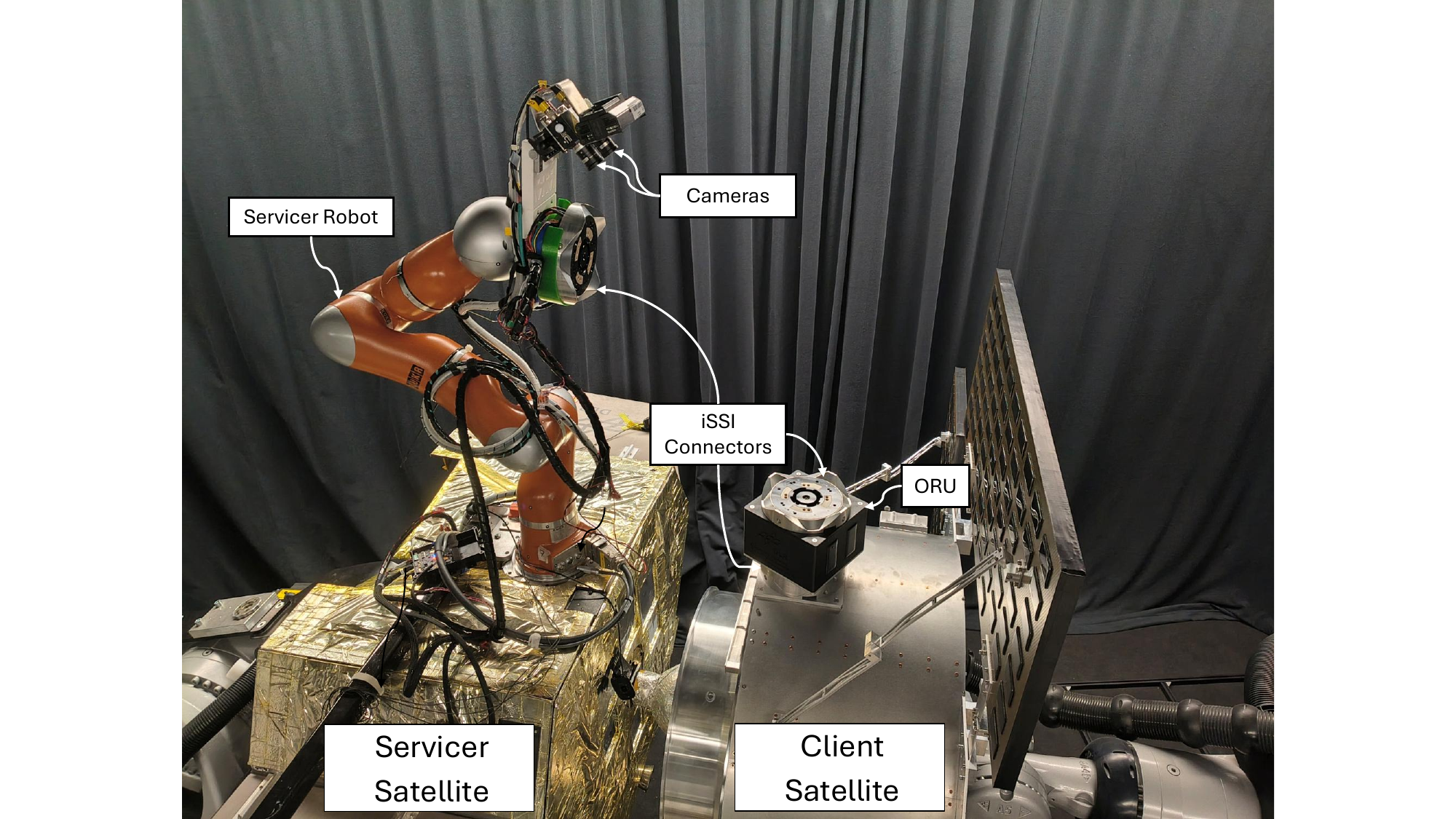}
\caption{\label{fig:intro:overview}Overview of the \gls{oru} assembly task -- these modules can replace defective units or provide upgrades to the client. We assume that the client has been successfully docked to the servicer satellite to enable manipulation. The \gls{oru} connects to both the end effector and the client satellite using the iBOSS ``iSSI'' interface. Thanks to impedance control, both connectors can be closed at the same time which is required during the assembly.}
\end{figure}

Recent developments in space technologies seek more sustainable and thus more affordable solutions.
To this end, for example, the iBOSS \cite{kortmann2015building,schervan2021new} standard has been proposed, enabling the vision of fully modular satellites.
Compared to today's satellites which are manufactured once and then used unchanged until their end of life, future satellites shall be extended, reconfigured and serviced.
Also for the ever-increasing number of relatively inexpensive small satellites, servicing is becoming a viable option \cite{levchenko2026oos}.

First concepts of on-orbit servicing can be found in literature. 
The ROTEX mission \cite{hirzinger1994rotex} in 1993 demonstrated assembly scenarios through a multisensory gripper realized via \gls{sc}.
Additionally, a free-floating object was detected and caught using visual servoing.
In the Japanese ETS-VII mission, this technology has been further refined \cite{landzettel2000dlr}.
Specifically for dexterous space missions, torque-controlled robot technology has been developed \cite{hirzinger2002lwr,beyer2018caesar,maier2019tina} and evaluated aboard the ISS within the ROKVISS mission \cite{hirzinger2005rokviss} as well as on a parabolic flight \cite{maurenbrecher2024robograv} with increasing complexity.

Advancing technologies for in-space manufacturing, several projects have recently achieved promising results as part of ESA \glspl{og}.
The research project MOSAR \cite{letier2024hotdock} designed technologies for modular satellites where parts are assembled and can be exchanged using a standardized HOTDOCK interface and a walking manipulator.
In the PULSAR project \cite{roa2022pulsar}, technologies for building a large mirror structure for future telescopes were presented in Earth-based demonstrators.
Similarly, the PERIOD project \cite{estable2022period} developed a breadboard demonstrator for \gls{isam} activities with the plan to realize the developments on board the Bartolomeo platform, an outboard laboratory of the \gls{iss}.
These projects do, however, only consider autonomous assembly and not teleoperation settings which allow the human to directly interact with the robotic arm.

As part of an on-orbit servicing procedure, where a client satellite is first docked to the servicer and then serviced, we consider the phase when the \textit{client satellite} has already been successfully docked to the \textit{servicer}.
Our aim is to provide a framework for the actual servicing task summarized in \Cref{fig:intro:overview} which we evaluate on the use case of assembling an \gls{oru} using the iBOSS ``iSSI'' interface \cite{kortmann2015building,schervan2021new}.
Previous works either use full autonomy, or resort to pure teleoperation, or teleoperation supported by few hand-coded \glspl{vf}, virtual force fields providing haptic aids for a human operator.
In contrast, our approach uses modular \glspl{vf} \cite{muehlbauer2026unified,muehlbauer2026lqt} combined with advanced impedance controllers \cite{muehlbauer2026stabilizing} allowing an operator to create and iteratively refine haptic aids.
Being implemented both \textit{locally} and/or on the \textit{remote} side, these aids either provide, in combination with a teleoperation controller \cite{panzirsch2022exploring}, haptic guidance to a human operator or allow for an autonomous execution of a previously refined motion.

In this paper, we first discuss related work in \Cref{sec:rel_work} and then revisit required methods for our work in \Cref{sec:background}.
Our main contribution, the teleoperation framework with \gls{sc} using haptic \glspl{vf}, including modification of the fixture and collaborative as well as autonomous execution, is described in \Cref{sec:teleop_sc}.
In \Cref{sec:ar_interface} we describe the augmented reality interface supporting the user visually while \Cref{sec:full_approach} describes the integration in the task of \gls{oru} assembly shown in \Cref{fig:intro:overview} on the \gls{oos-sim} system \cite{artigas2015oos}.
We evaluate our method with four expert users in \Cref{sec:evaluation} and conclude in \Cref{sec:conclusion}.

In summary, the key contributions of our work are:
\begin{enumerate}
	\item A teleoperation framework with an integrated \Acrlong{sc} component allowing for assisted teleoperation, modification of \Acrlongpl{vf} and automated execution of an optimized policy (\Cref{sec:teleop_sc});
	\item A user interface supporting the human operator during time-delayed teleoperation by simulating the commanded system state (\Cref{sec:ar_interface});
	\item An on-orbit servicing task where an \gls{oru} is connected to a client satellite (\Cref{sec:full_approach});
	\item The evaluation of the approach with multiple users (\Cref{sec:evaluation}).
\end{enumerate}

In the remainder of the paper, we describe our design choices, algorithms, implementation details and the evaluation on the \gls{oos-sim} testbed.
The supplementary video is available at \video; its contents are described in the \hyperref[sec:appendix:video]{Appendix}.

%%%%%%%%%%%%%%%%%%%%%%%%%%%%%%%%%%%%%%
\section{Related Work}
\label{sec:rel_work}
%%%%%%%%%%%%%%%%%%%%%%%%%%%%%%%%%%%%%%

Using a \textit{local model} of the manipulation task with \textit{local support}, our approach can be classified as Model-augmented Telemanipulation \cite{hulin2021model}.
In the following, we reference important related work concerning the technical implementation of our method.

\subsection{Teleoperation Control}
The communication delay between a human operator on ground and a robot in space relayed via geostationary satellites is typically  in the range of \SI{620}% \SI{622 \pm 66}
{\milli\second} \cite{artigas2016teleoperation}.
Therefore, the visual as well as haptic perception of the robot's environment is severely disturbed for the operator. 
Providing \gls{ff} on the haptic input device can help restore the feeling of immersion into the robot's environment to some extent. 
The control challenge in such delayed coupled network systems is that the communication delay potentially injects energy into the system due to a phase shift in control variables. 
This energy generation can lead to instability in the coupling inducing safety critical oscillations of the devices. 

Therefore, different methods were developed to dissipate the induced energy to ensure safe interactions.
Among them, a controller parametrization with constant damping determined via frequency-based analysis belongs to the most conservative solutions.
The wave variable method \cite{niemeyer2004telemanipulation} was one of the first teleoperation control schemes defined in the time-domain, easing the online adaptation of control variables depending on the delay range, for instance, as done in \cite{yoo2014adaptive}.
The \gls{tdpa}, one of the most prominent approaches applied in real space operations \cite{panzirsch2022exploring,panzirsch2025virtual}, intrinsically applies adaptive damping, rendering it one of the least conservative control methods.
It is a main component of the current IEEE standard for delayed teleoperation \cite{panzirsch20206dof}.
The \gls{tdpa} which is applied in this work provides energy observers and passivity controllers to measure and dissipate the energy introduced by the delay. 

\subsection{Shared Control with Virtual Fixtures}
\Acrlongpl{vf} have been introduced in the seminal work \cite{rosenberg1993virtualfixtures} as the 6-\gls{dof} robotic equivalent of a ruler guiding a pen on a paper.
Compared to pure teleoperation with \gls{ff} only coming from interactions with the environment, \glspl{vf} provide augmented feedback guiding a user along a task or keeping them outside of forbidden regions.
Most methods compute an attractor pose which is then applied to the robot using impedance control \cite{hogan1984impedance}, with an excellent overview of constraint calculation approaches given by \cite{bowyer2014active}.

In our work, however, we are not only interested in defining constraints once, but also in having dynamic constraints and allowing a user to update them.
Flexible \textit{adaptation} of constraints gives more freedom to the operator and does not require guides to be perfect from the beginning, but rather supports incremental improvement.
To this end, \cite{hagmann2021digital} suggest pairing geometry-defined \glspl{vf} with a state machine to update the constraints based on the current manipulation state.
Pruks and Ryu~\cite{pruks2022method} propose to let users define constraints based on primitives extracted from images.
On the satellite servicing use case of cutting through insulation material to reach a servicing point, \cite{xia2012augmented} use forbidden-region fixtures to guide a user; they also evaluate their method under time delay \cite{xia2013model}.
A limitation of these methods is that their constraints are based on primitive shapes, whereas our use case requires a more flexible representation.
Based on recently suggested methods for defining \glspl{vf} based on few via points \cite{muehlbauer2026lqt} and approaches to modify generated fixtures in real time \cite{muehlbauer2026nonparametric}, we seek to develop an approach that allows for a quick \textit{definition} of fixtures and their \textit{interactive adaptation} primarily in simulation.

Performing tasks under time delay has already been researched by \cite{rosenberg1993use} who use a \gls{vf} with up to \SI{450}{\milli\second} time delay and no measurable performance degradation.
On the insulation cutting task \cite{xia2013model}, time delays of up to a few seconds with locally implemented \glspl{vf} have been tested.
This task is, however, not really dependent on \gls{ff} from the remote side, which we found to be indispensable for a successful mating of connectors.
In our work, we thus seek to combine time-delayed \gls{ff} coming from the remote side with fixtures defined locally.
When a task has been successfully conducted using a modified fixture, the resulting model can also be sent to the remote robot to be executed \textit{autonomously}, closing the gap between human-in-the-loop and autonomous operation.

\subsection{Teleoperation User Interfaces}
Beyond the \textit{haptic} feedback considered in previous sections, \textit{visual} feedback is indispensable for delicate manipulation tasks.
One of the earliest works \cite{brunner1993multisensory} leverages a predictive display to provide the user with information on their actions even before feedback from the remote side arrives.
Similarly, \cite{ianni2002human} considers the interface design for task execution in \gls{sc} at various levels of human involvement for space manipulation tasks.
They provide a stereo camera view for the task of cleaning a telescope mirror and report the positive effect of a predictive display on task performance.

More recently, \cite{xia2012augmented,xia2013model} developed an interface pairing remote stereo images with an overlay of the assumed model of the remote side for the task of cutting the insulation of a satellite using forbidden-region \glspl{vf}.
This interface was later extended to an interactive planning system where the remote environment is sensed to create a virtual model by detecting known objects and modeling unknown objects, which can be updated by a human user.
The model is then used either in teleoperation with \glspl{vf} or in supervised autonomy mode \cite{kazanzides2021teleoperation}.

%\cite{garcialuna2024augmented} only vr

% an michi schicken: view preparation in vr https://ieeexplore.ieee.org/abstract/document/10323472

In this work, we extend a previous approach \cite{leutert2024ai}, leveraging rviz2\footnote{\label{footnote:rviz}\url{https://docs.ros.org/en/rolling/p/rviz2/}} to render a virtual camera view for overlaying model information to a stereo camera view.
This approach is extended to robustly handle time delay and a moving camera position.

%%%%%%%%%%%%%%%%%%%%%%%%%%%%%%%%%%%%%%
\section{Background}
\label{sec:background}
%%%%%%%%%%%%%%%%%%%%%%%%%%%%%%%%%%%%%%

\subsection{Time Delayed Teleoperation}
\begin{figure*}
\centering
\includegraphics[width=0.8\linewidth]{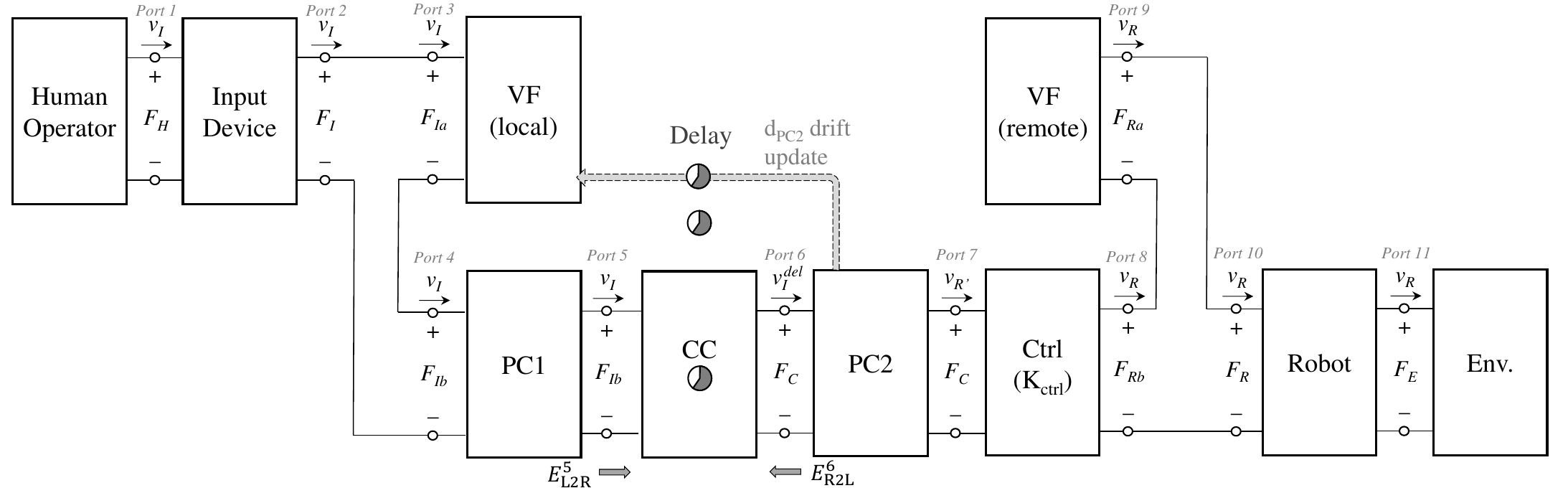}
\caption{\label{fig:background:np}Network representation of the control loop with passivity controllers (PC), \glspl{vf} and drift consideration $d_{PC2}$.}
\end{figure*}

The passivity controllers (PC) of the \gls{tdpa} achieve stabilization of the coupled system through dissipation of the excessive energy introduced by the communication delay.
To this end, the passivity controller PC1 (see Fig. \ref{fig:background:np}) on the operator attenuates the \gls{ff} to the operator while the one (PC2) on the robot side attenuates the velocity command to the robot (which consequently induces a position drift of delay- and motion-dependent severity).
In \cite{panzirsch2020safe,panzirsch2016integrating}, the authors have shown how especially \gls{ff} of external forces measured via dedicated sensors on the robot can be integrated into the teleoperation framework to ensure safe interactions at high-delay while at the same time nonetheless accelerating the manipulation procedures thanks to reduced position drift.
Still, in space applications, force torque sensors are often avoided due to costs and robustness concerns. 
This motivated the integration of \glspl{vf} and \gls{sc} in the focused OOS scenario.
%In order to ensure a level of safety and userfriendliness comparable with \cite{panzirsch2020safe}, in combination with a distance-specific (?? was this implemented in the end??) \gls{ff} threshold.
We applied the 6-\gls{dof} teleoperation framework of \cite{panzirsch2022exploring} with \gls{ff} computed by the robot-side impedance controller. 
Since expert users are trained to command velocities adequate for the delay range and avoid phases with high acceleration, the position drift caused by PC2 remains in an acceptable level in the considered delay range.
In future work, the centroid-based observer of \cite{cavenago2021contact} will be integrated which enables estimation of the external interaction wrench without relying on the estimation of base velocities.

\subsection{Virtual Fixtures from Sparse Via Points}
\glsreset{vf}
\glspl{vf} provide augmented haptic feedback to the human operator even without interaction with the remote environment.
In this work, we use impedance-controlled \glspl{vf} \cite{muehlbauer2024probabilistic,muehlbauer2026unified} to guide the operator along a \textit{trajectory} leading to the desired coupling pose.
Feedback wrenches $\bm{w}$ are calculated through the impedance control law
\begin{equation}
	\bm{w} = \bm{K}_{\mathrm{p},\mathrm{VF}} \Delta \bm{x}_\mathrm{VF} + \bm{K}_{\mathrm{d},\mathrm{VF}} \Delta \dot{\bm{x}}_\mathrm{VF}\label{eq:impedance_control}
\end{equation}
where $\Delta \bm{x}_\mathrm{VF} = \mathrm{Log}^\mathcal{M}_{\bm{x}_{\mathrm{ee}}}\left(\bm{x}_\mathrm{VF}\right)$ denotes the Riemannian logarithm map of the attractor $\bm{x}_\mathrm{VF}$ calculated by the \gls{vf} at the end effector pose $\bm{x}_\mathrm{ee}$ on the manifold $\mathcal{M}$, thus also enabling orientation control.
The attractor $\bm{x}_\mathrm{VF}$ is determined in the real time controller using interpolation on a trajectory of discrete poses \cite{muehlbauer2026unified}.
The velocity is given as $\Delta \dot{\bm{x}}_\mathrm{VF} = \dot{\bm{x}}_\mathrm{VF} - \dot{\bm{x}}_\mathrm{ee}$, and the damping matrix $\bm{K}_{\mathrm{d},\mathrm{VF}}$ is calculated using double diagonalization \cite{albuschaeffer2003cartesianimpedance} from stiffness $\bm{K}_{\mathrm{p},\mathrm{VF}}$ and the mass matrix of the robot to achieve an optimally damped behavior.
To enable a smooth fade-in of the fixture at full control of the human operator, we leverage a passivity-based approach \cite{muehlbauer2026stabilizing} which also supports varying stiffnesses in \eqref{eq:impedance_control}.

For creating probabilistic guiding trajectories, often, multiple demonstrations are required.
In on-orbit servicing, where such demonstrations are costly to impossible to obtain, methods for creating guides from sparse demonstrations are required.
We thus leverage the geometric \gls{lqt} formulation \cite{muehlbauer2026lqt}, which, based on given probabilistic \textit{via points} and the Riemannian Gaussian distribution \cite{zeestraten2017manifold,calinon2020gaussians}, creates a state evolution
\begin{align}
	\dot{\bm{x}}_{k+1} &= \Gamma_{\bm{x}_k \rightarrow \bm{x}_{k+1}} \left( \dot{\bm{x}}_{k} + \bm{u}_{k} \cdot \Delta t \right)\label{eq:riem_lqt_vel_update}\\
	\bm{x}_{k+1} &= \mathrm{Exp}_{\bm{x}_{k}}^\mathcal{M} \left( \dot{\bm{x}}_{k} \Delta t \right)\label{eq:riem_lqt_pos_update}
\end{align}
for states with time difference $\Delta t$ using minimal intervention control.
$\mathrm{Exp}_{\bm{x}_{k}}^\mathcal{M} \left( \cdot \right)$ denotes the Riemannian exponential on $\mathcal{M}$ at $\bm{x}_k$.
The cost function for $K$ states with $J$ probabilistic via points $\bm{x}_{\mathrm{via},j} = \mathcal{N} (\hat{\bm{\mu}}_j, \hat{\bm{\Sigma}}_j)$ described by mean $\hat{\bm{\mu}}_j$ and covariance $\hat{\bm{\Sigma}}_j$ and $K - 1$ commands $\bm{u}_k$
\begin{align}
	J(\bm{u}) &= \sum_{j=1}^J \mathrm{Log}_{\hat{\bm{\mu}}_j}^\mathcal{M} \left( \bm{x}_{*(j)} \right)^\top \hat{\bm{\Sigma}}_j^{-1} \mathrm{Log}_{\hat{\bm{\mu}}_j}^\mathcal{M} \left( \bm{x}_{*(j)} \right)\nonumber\\
	&~~~~+ \sum_{k=1}^{K-1} \bm{u}_k^\top \bm{R} \bm{u}_k \label{eq:lqt_riemann:costfcn}
\end{align}
where $\bm{x}_{*(j)}$ selects the state corresponding to the $j$-th via point and $\bm{R}$ is the control cost.
The resulting states $\bm{x}_k$ can be interpreted probabilistically by calculating the associated covariance
\begin{equation}
	\bm{\Sigma} = \bm{\mathcal{S}}^{\bm{u}} \left(\bm{\mathcal{S}}'^{\bm{u}\top} \bm{\Gamma}_{\bm{x} \rightarrow \hat{\bm{\mu}}}^\top \hat{\bm{\Sigma}}^{-1} \bm{\Gamma}_{\bm{x} \rightarrow \hat{\bm{\mu}}} \bm{\mathcal{S}}'^{\bm{u}} + \bm{R} \right)^{-1} \bm{\mathcal{S}}^{\bm{u}\top},\label{eq:lqt:cov}
\end{equation}
extracting the $k$-th block diagonal to obtain $\bm{\Sigma}_k$.
$\bm{\mathcal{S}}^{\bm{u}}$ relates updates to the control commands $\bm{u}_k$ with state $\bm{x}_k$ updates ($\bm{\mathcal{S}}'^{\bm{u}}$ with rows for which no via points are available dropped), $\bm{\Gamma}_{\bm{x} \rightarrow \hat{\bm{\mu}}}$ denotes the Riemannian \textit{parallel transport}.
We refer the reader to \cite{muehlbauer2026lqt} for details of these operations.
Already from two \textit{via points}, e.g., start and target poses for a manipulation, an initial guiding trajectory can be created.
We show in \Cref{sec:teleop_sc}, how we, inspired by \cite{muehlbauer2026nonparametric}, iteratively refine such guide to match task requirements.

\subsection{On Orbit Servicing Simulation}
For implementing and evaluating our approach, we leverage the \gls{oos-sim} facility at the German Aerospace Center (DLR) \cite{artigas2015oos}.
The full system is shown in \Cref{fig:intro:overview}.
It consists of a \textit{servicer satellite} with attached \textit{robot arm} that is used to capture and interact with a \textit{client satellite}.
Assuming that the \textit{client satellite} has been captured and docked, the manipulation task can be performed with the \textit{robot arm} which is in our case equipped with an iBOSS ``iSSI'' connector \cite{kortmann2015building,schervan2021new} allowing it to connect to an \gls{oru}.

%%%%%%%%%%%%%%%%%%%%%%%%%%%%%%%%%%%%%%
\section{Teleoperation With Shared Control}
\label{sec:teleop_sc}
%%%%%%%%%%%%%%%%%%%%%%%%%%%%%%%%%%%%%%
In the in-orbit servicing setting of mounting an \gls{oru} to a client satellite which we implement (\Cref{sec:full_approach}), haptic interaction with the environment is only encountered for the last phase of the task when the connectors of the \gls{oru} and the client satellite are in contact.
Pure teleoperation with \gls{ff} can thus only provide haptic cues once contact between connectors on the \gls{oru} and the client satellite is reached.
In contrast, \glspl{vf} can also provide guiding forces in the free motion phase before contact and as such assist in properly aligning interfaces, which is otherwise challenging when only visual feedback is available.

\subsection{Adaptive Virtual Fixtures from Sparse Via Points}
\begin{figure}
\centering
\includegraphics[width=\linewidth]{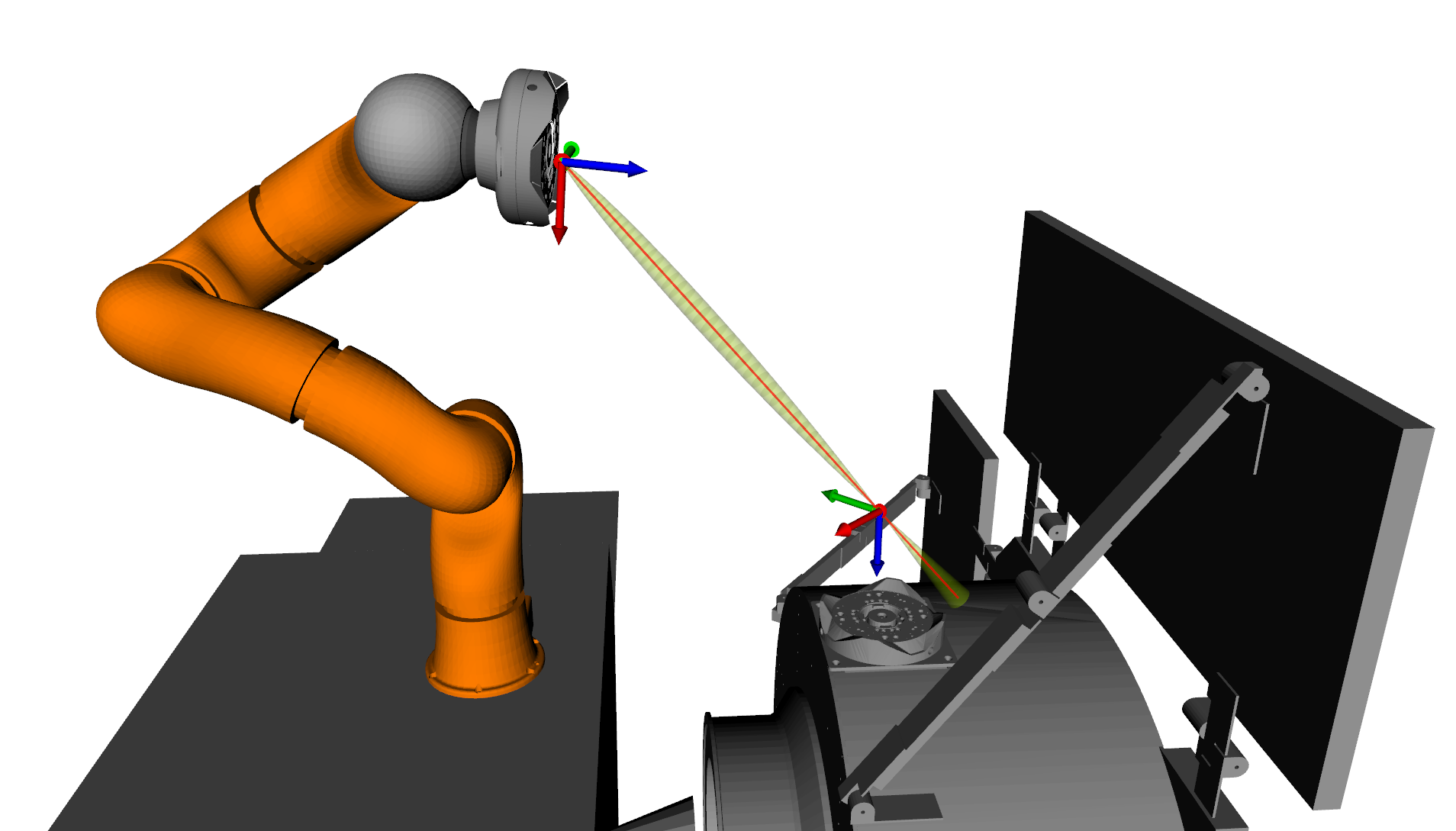}
\caption{\label{fig:teleop:fixture_init}\textit{Initial \gls{vf}} from start to goal pose, depicted by coordinate systems. Note that this fixture does not support a precise insertion into the target connector but needs adaptation (\Cref{fig:teleop:fixture_adapted}).}
\end{figure}
\begin{figure}
\centering
\includegraphics[width=\linewidth]{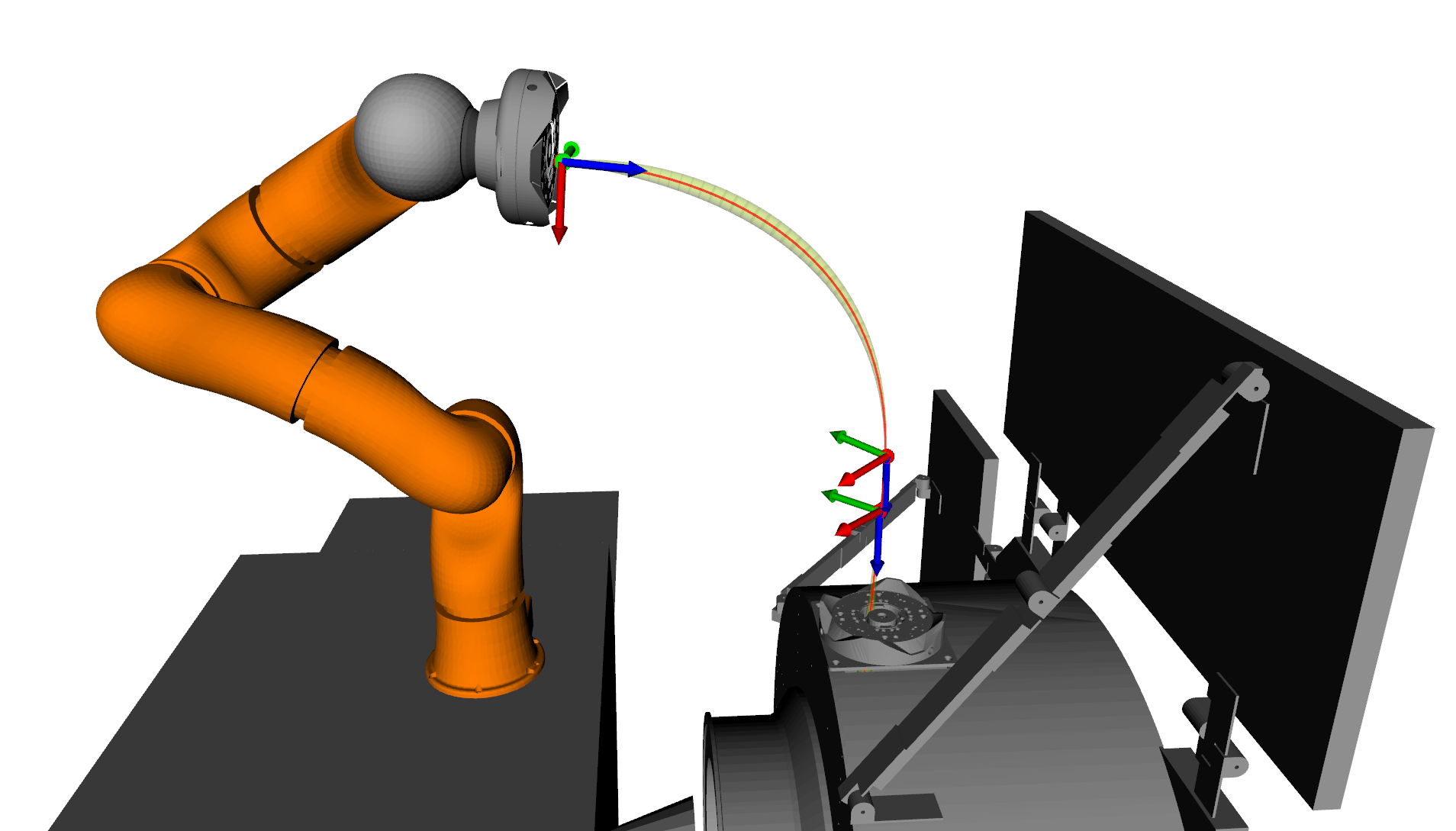}
\caption{\label{fig:teleop:fixture_adapted}\textit{Adapted} \gls{vf} supporting precise mating of the connectors.}
\end{figure}
Leveraging the probabilistic \gls{vf} formulation of \cite{muehlbauer2026lqt} (\Cref{sec:background}), we create an initial \gls{vf} from start and target poses (\Cref{fig:teleop:fixture_init}).
While such fixture already guides the operator to the connecting pose, approaching the pose for connecting the \gls{oru} is suboptimal.
To adapt the fixture, inspired by \cite{muehlbauer2026nonparametric}, we leverage human intuition and let the operator modify the \gls{vf} by adding additional via points.
To this end, we first determine the closest state \eqref{eq:riem_lqt_pos_update} $\bm{x}_{k_\mathrm{add}}$ on the existing fixture by minimizing the position distance
\begin{equation}
	k_\mathrm{add} = \argmin_k \left( \left|\left| \bm{x}_{k,\mathrm{pos}} - \bm{x}_{\mathrm{ee},\mathrm{pos}} \right|\right| \right).
\end{equation}
We subsequently add a new via point $\{ t_{k_\mathrm{add}}, \bm{x}_\mathrm{ee} \}$ with time of the closest state on the original trajectory to the cost function \eqref{eq:lqt_riemann:costfcn}, recalculating the state evolution.
As long as the modification is active, this via point gets updated in both time and pose, removing the via point from the last iteration and adding a new one.
The updated trajectory is then sent to the real-time controller, where the update \cite{muehlbauer2026nonparametric}
\begin{equation}
	\bm{x}_{k} \left( t \right) = \mathrm{Exp}_{\bm{x}_{k,\mathrm{old}}} \left( \mathrm{min} \left( \frac{t - t_0}{\Delta t_\mathrm{fade}}, 1 \right) \mathrm{Log}_{\bm{x}_{k,\mathrm{old}}} \left( \bm{x}_{k,\mathrm{new}} \right) \right)
\end{equation}
is calculated for every point on the trajectory at every time step to achieve a smooth transition between fixtures.
$\bm{x}_{k,\mathrm{old}}$ denotes trajectory poses before an update is received, $\bm{x}_{k,\mathrm{new}}$ the updated poses, $t_0$ the start of the fading and $\Delta t_\mathrm{fade}$ the desired fading time.
As visualized in \Cref{fig:teleop:fixture_adapted}, we can thus create an updated fixture better suited to perform the operation.

\subsection{Combining Virtual Fixtures with Time-Delayed Teleoperation}
In the undelayed case, we have already implemented \glspl{vf} on the remote robot side with the human operator receiving feedback through the teleoperated coupling \cite{muehlbauer2022multiphase,muehlbauer2024probabilistic}.
An implementation on the remote side allows for incorporating information only available there, such as through an end effector camera, as well as the calculation of target coordinates without transformations or position drift.
In the delayed case, however, this implementation leads to a delayed \gls{ff} to the operator, rendering the guides less useful.
As we only consider position-based trajectories that do not change with sensor information, \glspl{vf} used for \gls{ff} to the human operator can also be rendered \textit{locally} in our case.
We still keep a \gls{vf} implementation on the \textit{remote side} to be used for autonomous execution.

For a \textit{local} fixture implementation, the pose of the robot on the remote side needs to be available locally to meaningfully render guiding fixtures.
This can be achieved by storing offset poses between input and remote sides when coupling their motions to calculate remote coordinates from the input device \cite{muehlbauer2026lqt}.
The teleoperation controller (\Cref{sec:background}) might, however, induce position drift $d_{\mathrm{PC}2}$ on the remote robot to ensure passivity of the coupled system, resulting in a mismatch of estimated and actual pose of the remote side.
With the drift being independent in position and orientation space, $d_{\mathrm{PC}2} = (\bm{R}_\mathrm{offs}, \bm{p}_\mathrm{offs})$ can be calculated as
\begin{align}
	\bm{R}_\mathrm{offs} = \bm{R}_\mathrm{des}^{-1} \bm{R}_\mathrm{ctrl}\\
	\bm{p}_\mathrm{offs} = \bm{p}_\mathrm{ctrl} - \bm{p}_\mathrm{des}
\end{align}
on the remote side.
$(.)_\mathrm{des}$ denotes the desired position and orientation while $(.)_\mathrm{ctrl}$ are the same quantities modified by the teleoperation controller.
This drift is sent back to the input device via the time-delayed communication channel, where it is low-pass filtered with a \SI{0.5}{\hertz} cutoff to ensure smooth pose changes.

\subsection{Interaction in Tool Frame}
\begin{figure}
\centering
\includegraphics[width=\linewidth,page=2]{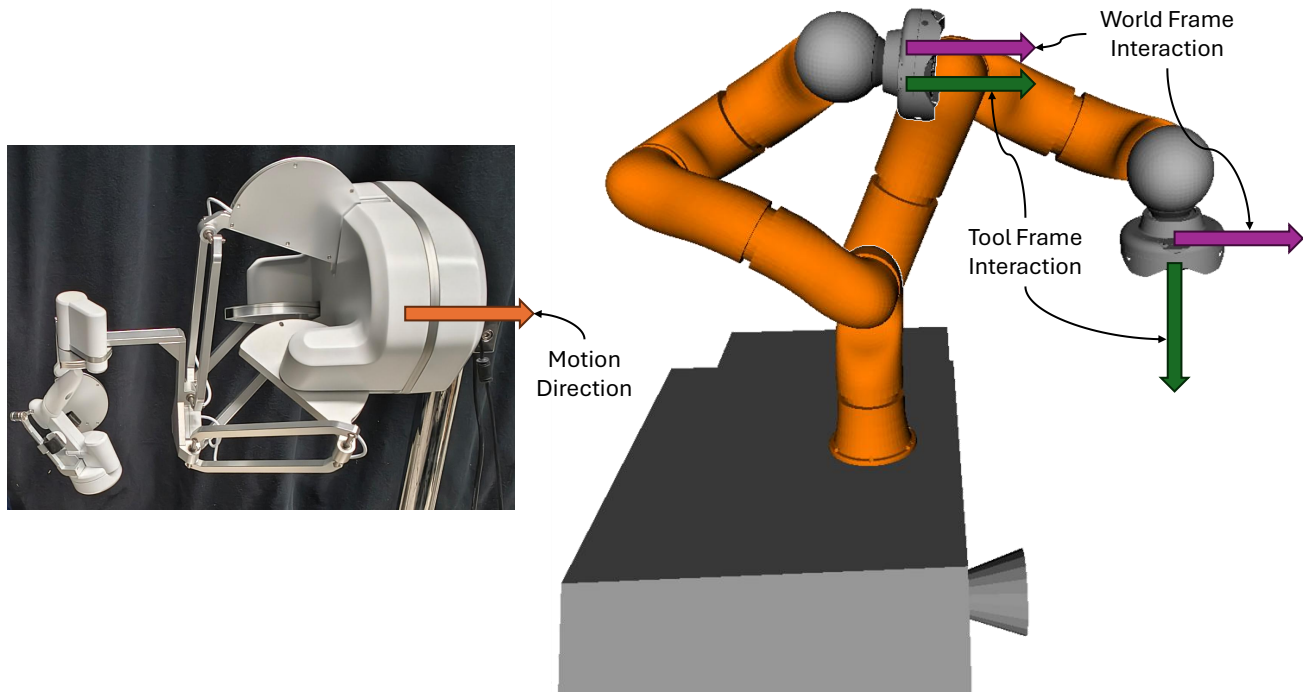}
\caption{\label{fig:teleop:toolframe_interaction}A \textit{motion direction} on the haptic input device corresponds to the same motion in world coordinates on the remote robot in \textit{world frame interaction} regardless of robot configuration, while in \textit{tool frame interaction}, the motion is rotated in world coordinates as it acts on tool coordinates.}
\end{figure}
In the teleoperation setup shown in \Cref{fig:intro:overview}, the camera used for visual feedback to the operator is mounted at the end effector of the robot.
From the operator perspective, this thus leads to a continuously changing interaction frame depending on the current position and orientation of the end effector.
As explored by \cite{chen2026experimental}, a mismatch between visual and actual manipulation frame causes performance degradation.
To fix this mismatch, \cite{wu2023camera} propose a simple correction method, rotating the camera image around its $z$ axis to align camera and interaction coordinates.
In our case, such simple correction is, however, not applicable as our task induces significant rotations also around other axes.

For an interaction in world frame - which works for a stationary camera and moving robot - as done in \cite{muehlbauer2026lqt}, after a potential rotation of coordinates to match base frame misalignment, input device to remote robot coordinates are transformed using a delta transformation recorded when coupling both sides.
In contrast, for interaction in the tool frame, we integrate pose increments at each time step in the tool frame, resulting in
\begin{align}
	\bm{H}_{\mathrm{des}, k+1} = \bm{H}_{\mathrm{des}, k}
	\begin{pmatrix}
		\Delta \bm{R} & \Delta \bm{p}\\
		\bm{0} & 1
	\end{pmatrix} \label{eq:remote_pose_desired}
\end{align}
with $\Delta \bm{R} = \bm{R}_{\mathrm{inp},k} \bm{R}_{\mathrm{inp},k-1}^\top$ and $\Delta \bm{p} = \bm{p}_{\mathrm{inp},k} - \bm{p}_{\mathrm{inp},k-1}$.
Velocities have to be transformed accordingly: a velocity in \textit{world frame} of the haptic input device corresponds to a velocity in \textit{tool frame} of the remote robot.
Wrenches calculated by the \glspl{vf} and the teleoperation controller in \textit{tool frame} of the remote robot $\bm{w}_\mathrm{rem} = (\bm{f}_\mathrm{rem}^\top, \bm{\tau}_\mathrm{rem}^\top)^\top$ have to be transformed inversely, i.e.
\begin{align}
	\bm{f}_\mathrm{inp} &= \bm{R}_\mathrm{inp} \bm{f}_\mathrm{rem}\\
	\bm{\tau}_\mathrm{inp} &= \bm{R}_\mathrm{inp} \bm{\tau}_\mathrm{rem}.
\end{align}

We visualize the differences between an interaction in \textit{world frame} and in \textit{tool frame} for different robot configurations in \Cref{fig:teleop:toolframe_interaction}.

\subsection{Automated Policy Execution}
If the policy is accurate enough, parts of a servicing task or even the full task can be executed autonomously.
This especially applies if motions have been refined as previously described.
To automatically execute a trajectory, we extend the approach described in \cite{muehlbauer2026unified}.
First, the direction to the next pose is determined to
\begin{equation}
	\bm{\delta} = \mathrm{Log}_{\bm{x}_k} \left( \bm{x}_{k+1} \right),
\end{equation}
where $\bm{x}_k$ and $\bm{x}_{k+1}$ are the two closest points on the current trajectory.
After rotating $\bm{\delta}$ into tool coordinates \cite{muehlbauer2026unified}, we subsequently normalize $\bm{\delta}$ to achieve a desired translational velocity $v_\mathrm{des}$ in \eqref{eq:norm_trans_velocity} and a maximum rotational velocity $\omega_\mathrm{max}$ in \eqref{eq:rot_vel_1}-\eqref{eq:rot_vel_2}, i.e.
\begin{align}
	\dot{\bm{x}}_\mathrm{aut} &= v_\mathrm{des} \frac{\bm{\delta}}{\left|\left|\bm{\delta}(1:3)\right|\right|}, \label{eq:norm_trans_velocity}\\
	\alpha &= \mathrm{min} \left( \frac{\omega_\mathrm{max}}{\left|\left|\dot{\bm{x}}_\mathrm{aut}(4:6)\right|\right|}, 1 \right),\label{eq:rot_vel_1}\\
	\dot{\bm{x}}_\mathrm{aut,lim} &= \alpha \dot{\bm{x}}_\mathrm{aut}.\label{eq:rot_vel_2}
\end{align}
The resulting velocity $\dot{\bm{x}}_\mathrm{aut,lim}$ is then used in the velocity controller \cite{muehlbauer2026unified} to calculate the automation wrench
\begin{equation}
	\bm{w}_\mathrm{aut} = \bm{D}_\mathrm{aut} \left( \dot{\bm{x}}_\mathrm{aut,lim} - \dot{\bm{x}}_\mathrm{ee} \right)
\end{equation}
where $\bm{D}_\mathrm{aut}$ is a damping matrix.
$\bm{w}_\mathrm{aut}$ is then added to the wrench of the \gls{vf} before being applied to the robot.

%%%%%%%%%%%%%%%%%%%%%%%%%%%%%%%%%%%%%%
\section{Augmented Reality User Interface}
\label{sec:ar_interface}
%%%%%%%%%%%%%%%%%%%%%%%%%%%%%%%%%%%%%%
\begin{figure}
\centering
\includegraphics[width=\linewidth]{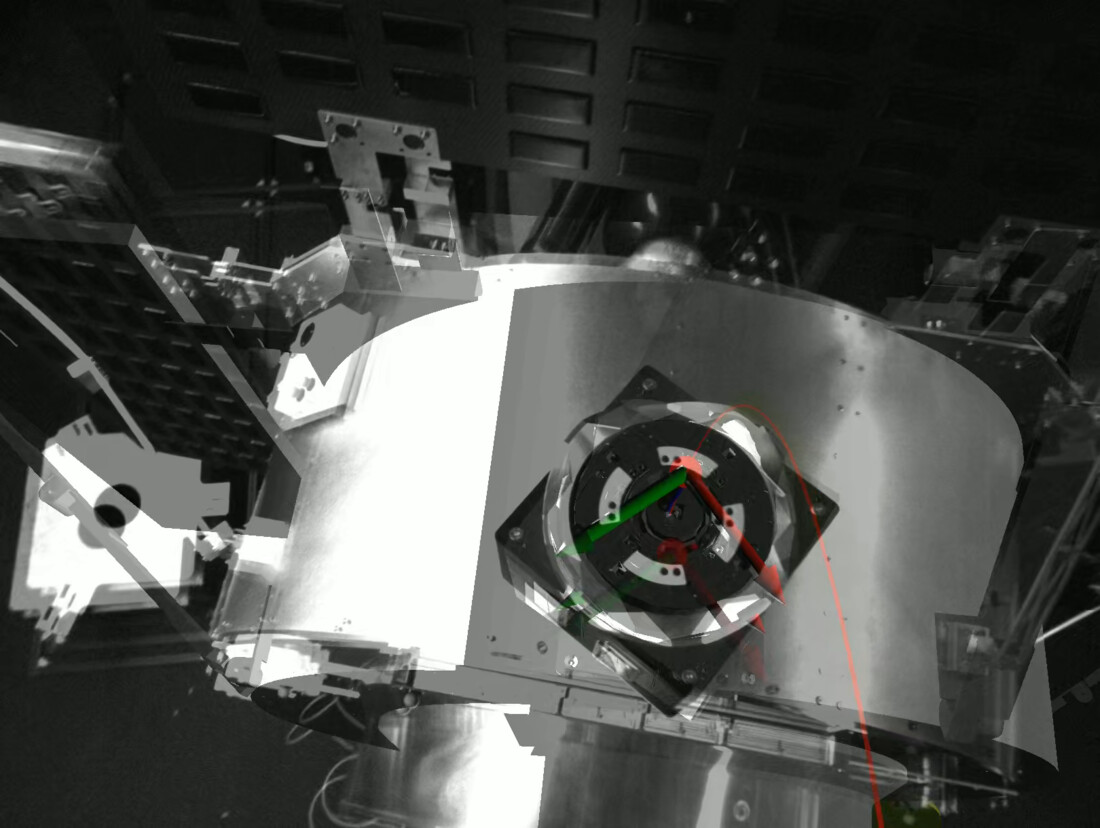}
\caption{\label{fig:ar_interface:overview}Left eye view of an augmented visualization. On top of the real camera image seeing the client satellite with \gls{oru} mounted to it, overlaid models can be seen at a slight offset, which is caused by both calibration errors and predictive display. The red line shows the trajectory fixture defined by the via points visible as coordinate systems.}
\end{figure}
Besides force feedback as described in the previous section, visual feedback is especially important for precisely aligning the connectors.
We take inspiration from the approach described in \cite{leutert2024ai}, where real camera images are overlaid by a rendering of the constraints.

\Cref{fig:ar_interface:overview} shows the operator view (left eye) during telemanipulation with our method.
Real camera images arrive after a (simulated) time delay and are overlaid with a rendering from a virtual camera in rviz2\footref{footnote:rviz} positioned at the desired pose of the remote robot \eqref{eq:remote_pose_desired}, thus not being affected by the time delay.
As already explored in \cite{ianni2002human}, such \textit{predictive display} offers advantages for the human operator, by providing early feedback of their actions.
The effect of this visualization at different delays is clearly visible in the supplementary video.
Note that the robot rendering itself experiences \textit{half} of the actual time delay, as it is rendered in sync with the actual robot, not experiencing the delay of the feedback channel to the human operator.
%One could also predictively display the robot pose using inverse kinematics from the desired pose, however, as the robot is not seen in the rendered camera images, we omitted this step.

Our full pipeline thus contains the acquisition of real and simulated camera images and a component delaying the real camera images and overlaying the simulated image to obtain images to be displayed to the left and right eye of the human operator.
These resulting images are finally rendered on a HTC Vive Pro\footnote{\url{https://www.vive.com/us/support/vive-pro-hmd/category_howto/about-the-headset.html}} head-mounted display using the Monado runtime\footnote{\url{https://monado.dev/}} to enable stereoscopic vision.

%%%%%%%%%%%%%%%%%%%%%%%%%%%%%%%%%%%%%%
\section{In-Space Satellite Servicing}
\label{sec:full_approach}
%%%%%%%%%%%%%%%%%%%%%%%%%%%%%%%%%%%%%%
\begin{figure}
\centering
\includegraphics[width=\linewidth,page=3,trim={0 0 0 270},clip]{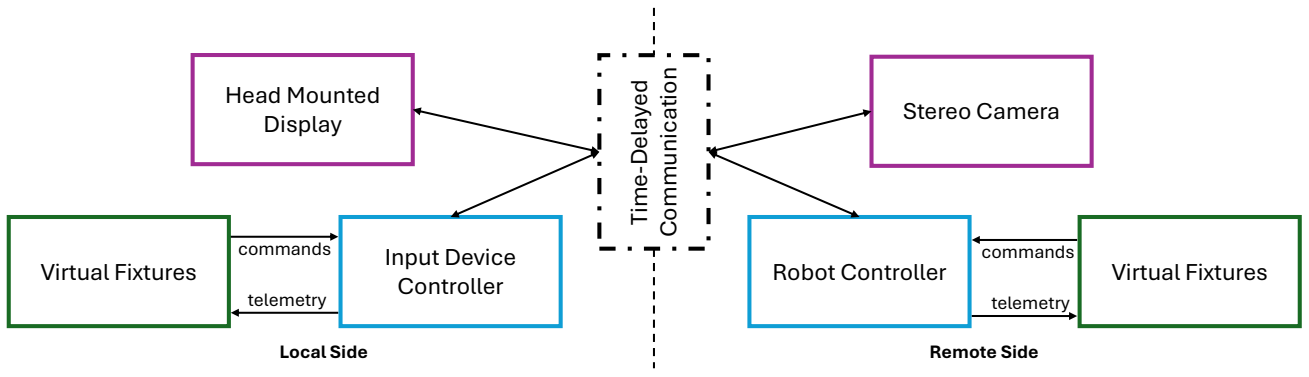}
\caption{\label{fig:full_approach:overview}Key software components of our approach.}
\end{figure}
With visual feedback available from the augmented reality component (\Cref{sec:ar_interface}) and teleoperation and \gls{sc} providing stable haptic interaction with augmented force feedback (\Cref{sec:teleop_sc}), we can set up the whole teleoperation scenario as depicted in \Cref{fig:intro:overview}.
An overview of all components of our approach is given in \Cref{fig:full_approach:overview}, which we detail in the following.

\subsection{Hardware Components}
\subsubsection{Haptic Input Device}
\begin{figure}
\centering
\includegraphics[width=\linewidth]{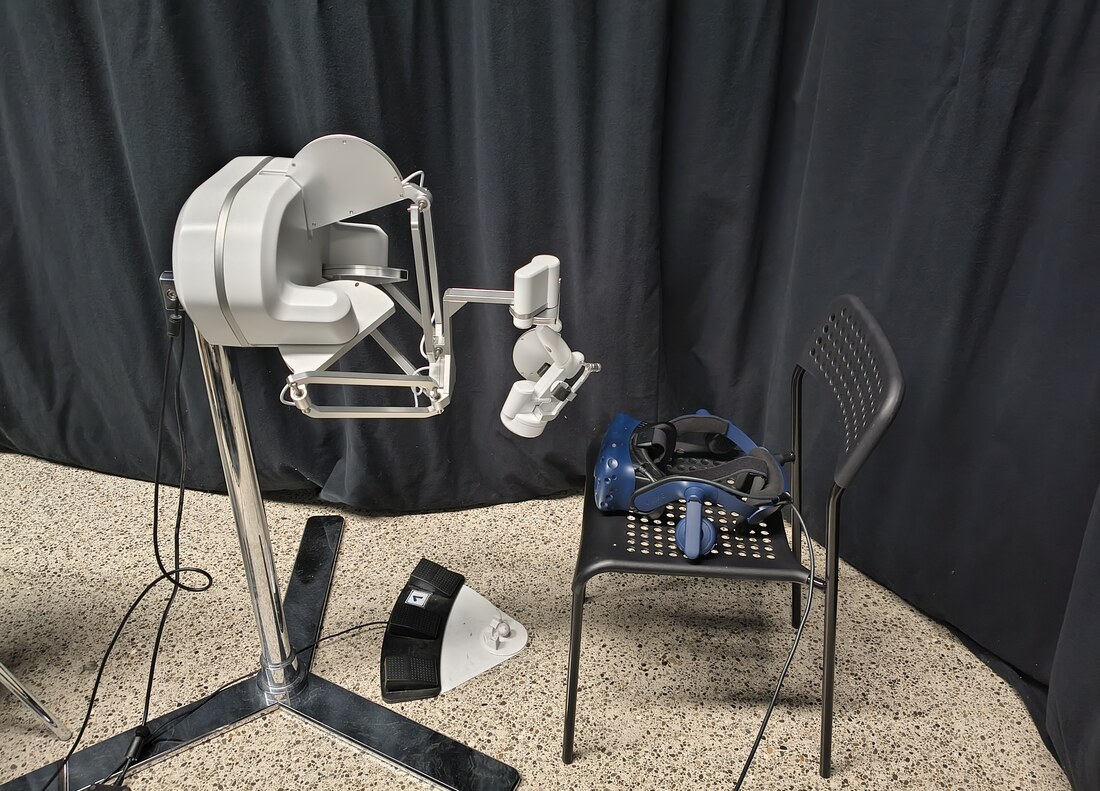}
\caption{\label{fig:full_approach:lambda}Haptic input station with Force Dimension lambda.7 haptic input device, footpedals for resetting the controller, coupling the interfaces and clutching the teleoperation and HTC Vive head-mounted display.}
\end{figure}
As input device for the human operator and to render force feedback, we use the Force Dimension lambda.7\footnote{\url{https://www.forcedimension.com/products/lambda}} haptic device depicted in \Cref{fig:full_approach:lambda}, a larger version of the kinematically similar sigma.7 device which has, among others, already been used in telesurgery \cite{tobergte2011sigma}.
With $7$ actuated \glspl{dof} - $6$ for all Cartesian \glspl{dof} and an additional gripping \gls{dof} - we can give both translational force and rotational torque feedback and use the gripping \gls{dof} as additional enabling switch.
While a feedback rate of \SI{4}{\kilo\hertz} would be supported by the device, we deliberately only update the force commands at \SI{1}{\kilo\hertz} to match the control rate of the remote robot.

As the input device has a much smaller workspace than the servicer robot, \textit{indexing} is required to perform large motions.
This operation decouples the remote robot from the input device, keeping $\bm{H}_\mathrm{des}$ constant while only updating $\bm{H}_\mathrm{inp}$, before restoring the coupling through \eqref{eq:remote_pose_desired}.

\subsubsection{Servicer Robot}
As servicer robot depicted in \Cref{fig:intro:overview}, the KUKA LBR 4 with \SI{1}{\kilo\hertz} control cycle is used in torque control mode.
We render Cartesian wrenches from the controller through the well-known equation \cite{murray2017mathematical} $\bm{\tau} = \bm{J}^\top \bm{w}$ with Jacobian $\bm{J}$; starting from a joint configuration with high manipulability, no nullspace controller was required, although such controller should be used for more complex tasks.

At the end effector, the robot is equipped with an iBOSS ``iSSI'' connector to be able to interface with the \gls{oru}.
This interface is connected to the control computer via a \gls{can} bus.
Cyclic messages are sent about the interface and coupling status, while requests to perform each of the $3$ coupling stages, the homing sequence, power on the motor or a reboot can be sent asynchronously.
Presence of the \gls{oru} can be determined if its messages are received; in this case, mass and inertia values for gravity compensation are adjusted in the robot controller.

\subsubsection{Orbital Replacement Unit}
\begin{figure}
\centering
\includegraphics[width=\linewidth]{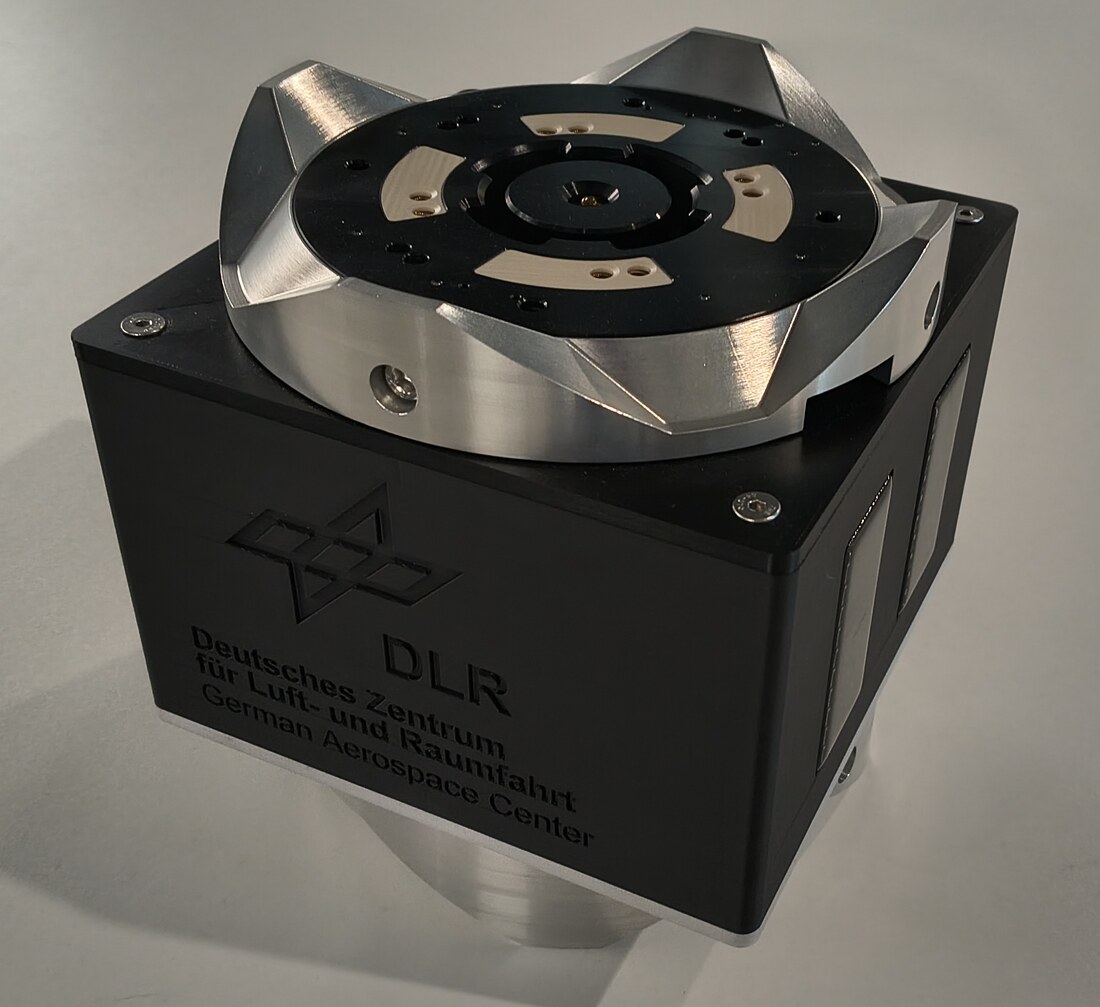}
\caption{\label{fig:full_approach:oru}The \Acrlong{oru} which we assemble to the client satellite. It is equipped with iBOSS ``iSSI'' interfaces on both sides; on the upper side a \textit{passive} version of the interface can be seen which can receive power and be coupled to an \textit{active} version but does not have a motor itself. The lower side (not visible) has the \textit{active} interface variant, thus being able to connect to the client satellite.}
\end{figure}
The \gls{oru} as depicted in \Cref{fig:full_approach:oru} is equipped with an ``iSSI'' interface on opposite sides - a passive one facing the robot and an active interface to connect to the client satellite.
When the passive interface is connected to the robot, it receives power and \gls{can} connectivity from the counterpart mounted on the robot, thus powering the active interface on the other side.
This allows the \gls{oru} to be mounted to the passive interface on the client satellite.
After the connection has been established, the robot can be disconnected as can be seen in the supplementary video.
A simple Python script is used to trigger the coupling and decoupling procedures, retrying operation in case of errors.

Note that connecting the \gls{oru} to both the robot end effector and the client satellite creates a rigid connection, which is only possible thanks to the impedance control of the servicer robot.
A rigid connection of two position-controlled robots without flexible element in between would cause a safety risk.
While in our setup, the \gls{oru} is empty besides the connectors and required interfacing hardware, in a space mission, it would provide additional or replacement capabilities to the client satellite.

\subsection{Software Components}
Individual software components are orchestrated and communicate with the middleware \textit{links and nodes} \cite{schmidt2026ln}, hardware components - namely the servicer robot, the haptic input device and the iSSI interfaces - are abstracted by the robotkernel\footnote{\url{https://robotkernel.org}}.
Our work focuses on the robot and input device controllers which we detail in the following.

\subsubsection{Controller Implementation}
Our approach requires two controllers, one for the \textit{remote robot} and one for the \textit{haptic input device}.
With the teleoperation controller (\Cref{sec:background}) on the remote side calculating target poses for an impedance controller, we use standard impedance control with a translational stiffness of \SI{600}{\newton\per\metre} and rotational stiffness of \SI{10}{\newton\metre\per\radian}.
Double diagonalization \cite{albuschaeffer2003cartesianimpedance} is used to calculate optimal damping factors.

On the input side, we combine force feedback from the teleoperation controller when both robots are \textit{coupled} with local damping realized using double diagonalization and nominal controller stiffness on the remote side and an impedance controller holding the device stationary when the gripper is released.
\gls{vf} forces are also rendered in \textit{decoupled} state to prepare the operator for the forces expected when coupling.

The \glspl{vf} are implemented identically on both sides with a standalone controller process for each side, interfaced using \textit{links and nodes}.
A previous version of the implementation has been described in detail in \cite{muehlbauer2025control} for a space robotic arm where it was also integrated in a space-ready software stack \cite{muehlbauer2025software}.
We use an extended version of this software stack, implementing the additional features detailed in the previous sections.

\subsubsection{Communication Simulation}
We simulate the variable round trip time delay of \SI{622 \pm 11.5}{\milli\second} which is similar to the delays experienced by \cite{artigas2016teleoperation} during teleoperation via geostationary satellites.
At each simulation time step, the current time delay is sampled from the Gaussian random variable $t_d = \mathcal{N} \left( 311, 33 \right)$ with mean \SI{311}{\milli\second} and variance of \SI{33}{\milli\second^2} with both directions sharing the same delay for this time step.
Implementing this time delay on both \textit{incoming} and \textit{outgoing} messages from the controller on the local side by selecting the message at the respective delay, the aforementioned time delay is achieved.
With messages being timestamped, messages older than those already received are discarded.
The augmented reality component described in \Cref{sec:ar_interface} subscribes to those delayed messages and delays image messages arriving from the remote camera accordingly.

%%%%%%%%%%%%%%%%%%%%%%%%%%%%%%%%%%%%%%
\section{Evaluation}
\label{sec:evaluation}
%%%%%%%%%%%%%%%%%%%%%%%%%%%%%%%%%%%%%%

We show the system operation in the supplementary video, including the modification of guides, teleoperated assembly of the \gls{oru} with time delay and an automated execution of the whole policy.
In this evaluation, we detail results of a preliminary user study with four teleoperation experts\footnote{Ethical approval obtained from the ``Geschäftsstelle Forschungsethik'' of the German Aerospace Center (DLR) under number 15/24.} as users - who, from their experience with teleoperation systems, would also be qualified to use this system on a real mission.
We also compare to a fully automated execution.

\begin{figure}
\centering
\includegraphics[width=\linewidth]{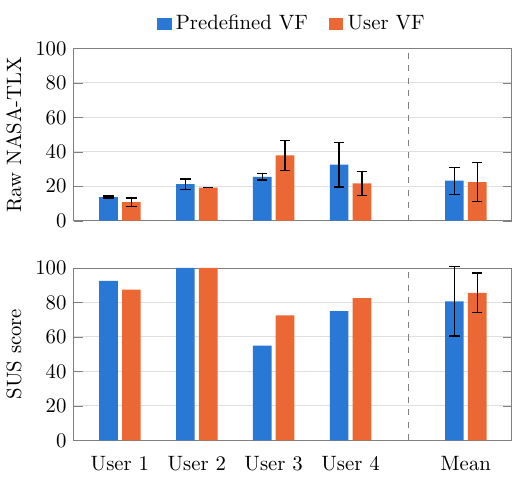}
\caption{\label{fig:evaluation:subjective_results}Subjective measures using the SUS questionnaire (asked once per condition; higher=better; maximum possible value $100$) and the NASA TLX (asked per trial; lower=better; minimum possible number $6$). Error bars denote the standard deviation, where applicable.}
\end{figure}

\subsection{Evaluation Scenario and Protocol}
In the pilot study, the \gls{oru} is already mounted at the end effector, the task is to mount it to the client satellite.
We consider a placement successful when the connection can be established with the \gls{oru} being securely locked to the client satellite.
To restrict the experimental protocol to a reasonable time - in total, \SI{1}{\hour} for the whole protocol including familiarization - we do not decouple the robot from the \gls{oru}.
The motion corresponding to decoupling is, however, simpler than the docking itself, as contact only needs to be broken which can be seen in the supplementary video.
As preliminary tests showed that due to poor vision, the task is not possible in reasonable time in pure teleoperation, we did not use this as a baseline condition.

The experiments with users are split in three phases: familiarization, assembly with a predefined \gls{vf} and adaptation of a \gls{vf} from an initial version (seen in \Cref{fig:teleop:fixture_init}) to a usable variant (for example shown in \Cref{fig:teleop:fixture_adapted}) followed by an assembly with this fixture.
In the \textit{familiarization} phase, we let the subjects perform the assembly with the predefined fixture until they felt sufficiently familiar with the teleoperation system and visual feedback to successfully perform the docking operation.
This was achieved with two docking trials on average, with one person performing a third trial.

In the second phase, we let the users perform the assembly with the \textit{predefined \gls{vf}} twice and record the results.
Users were questioned about their task load after each trial using the NASA TLX questionnaire~\cite{hart1988development}.
The usability of the system using the System Usability Scale \cite{brooke1996sus}, followed by open questions about the method, was surveyed after both trials.

In the third phase, we first let the users \textit{adapt an initial \gls{vf}} on the real system without time delay to a usable variant, followed by the same evaluation of the resulting guide as with the predefined fixture.

\subsection{Results}
\begin{figure}
\centering
\includegraphics[width=\linewidth]{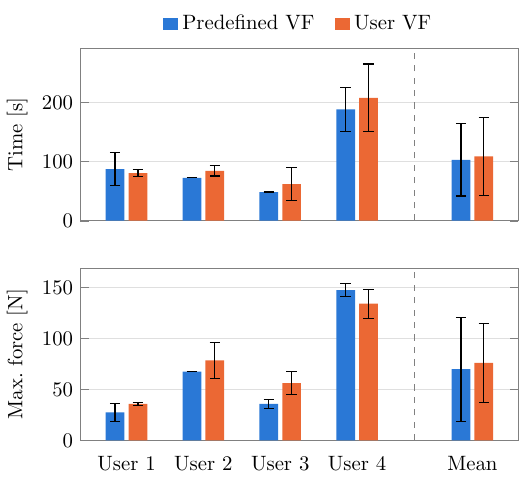}
\caption{\label{fig:evaluation:objective_results}Objective results for manipulation time and maximum force in $z$ direction for joining the connectors. Error bars denote the standard deviation.}
\end{figure}

We summarize subjective measures in \Cref{fig:evaluation:subjective_results} and objective results in \Cref{fig:evaluation:objective_results}.
Users achieve a success rate of \SI{100}{\percent} for both the predefined and their user-defined fixtures - this is not a given as the connectors need to both be mated correctly and with enough force for the coupling to succeed.
Overall, we see a good usability with SUS values $> 68$ being considered above average and low effort according to the NASA TLX scale.
For both completion time and the maximum mating force (as commanded by the remote teleoperation controller) we have one user as outlier; overall, we believe that a successful completion of the task should be possible at well below \SI{50}{\newton} of force exerted and in less than \SI{100}{\second}.

The biggest issue reported during the evaluation was the vision display having outages during all trials, as our recording of internal controller data of the trials severely impacted network throughput at the recording PC, which was also used as computer connected to the VR display.
Furthermore, camera placement proved to be suboptimal as the iBOSS connector was hard to see in the camera stream.
Additionally, users mentioned that rendered objects could be colored differently for a better distinction from the real camera images.

\begin{figure}
\centering
\includegraphics[width=\linewidth]{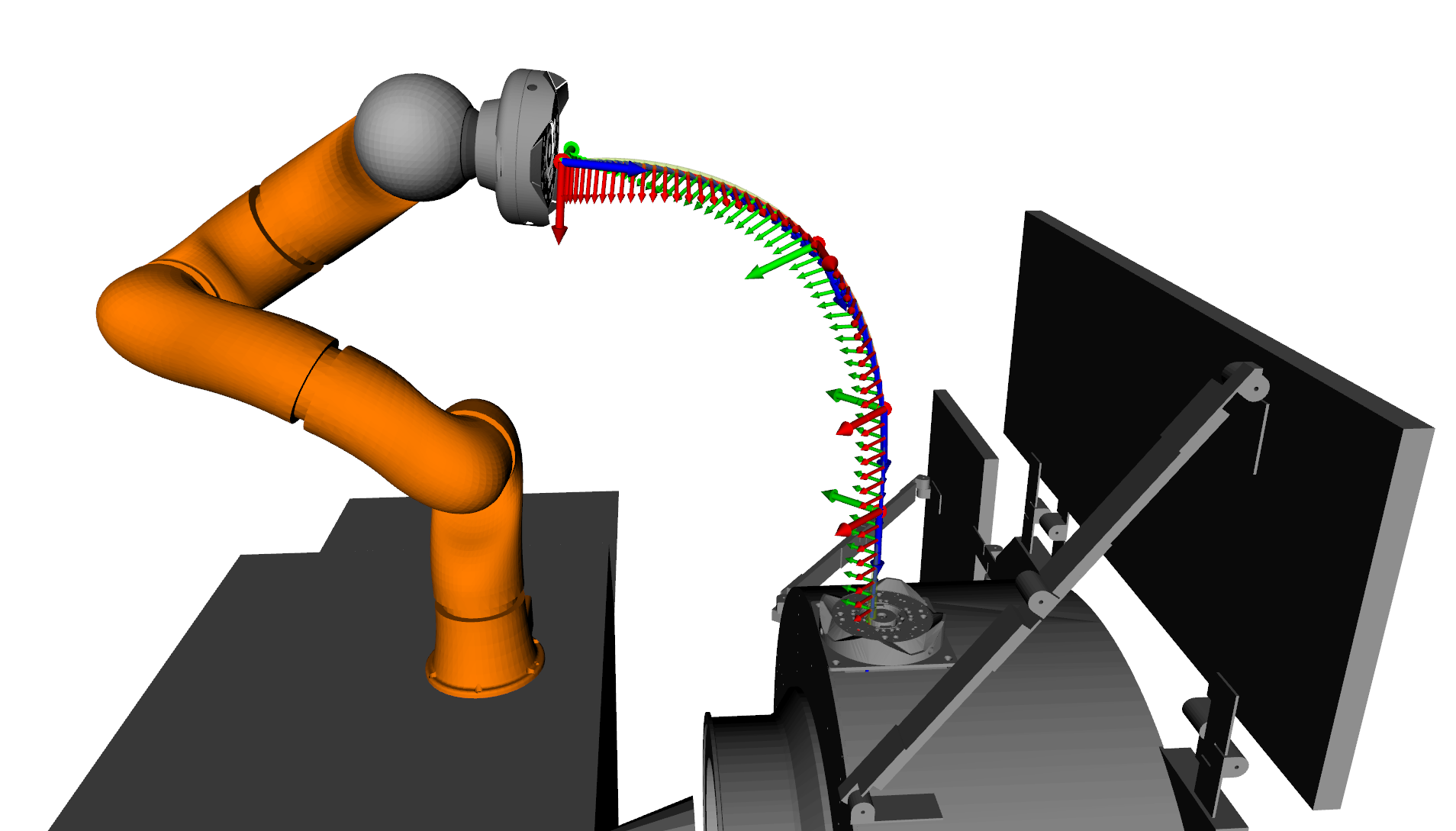}
\caption{\label{fig:evaluation:michi_fixture}Fixture modification created by a participant of the pilot study with additional modification (second coordinate system from the left) with additional orientation change.}
\end{figure}

In \Cref{fig:evaluation:michi_fixture}, we visualize the fixture modified by one study participant.
Although not strictly required, the user added a second modification (second longer coordinate system seen from the left), rotating the end effector around its $z$ axis to achieve an increased clearance from the solar panel on the client satellite.
This highlights that large modifications are possible with our approach, showcasing its versatility.

As items for improvement of the teleoperation and force feedback channel, subjects suggested to use \textit{measured} instead of \textit{computed} force feedback - which would necessitate a force / torque sensor at the end effector as well as a filtering of the passivity controller to achieve smoother force profiles.
Furthermore, a small guiding force to indicate trajectory direction as well as visual feedback about closeness to the target was suggested.
Overall, users were, however, impressed by the quality of guidance and force feedback, allowing them to perform this task successfully despite the high time delay.

\subsection{Discussion}
In the experiments with teleoperation experts, every user successfully modified the \gls{vf} and performed the \gls{oru} assembly task both with the predefined and their modified \gls{vf}.
Crucial to the mating success, also in the authors' subjective trials, was the haptic force feedback from the remote side, enabling an accurate exertion of the force required.
We believe that this showcases the usefulness of the approach - even with little training, high time delay and suboptimal visual feedback, our method helped with successful task execution.

Note that for all experiments, we used the same poses for starting the manipulation and for placing the \gls{oru} and are thus not simulating perturbations.
Within the reachable region of the robot, the probabilistic \gls{vf} \cite{muehlbauer2026lqt} naturally generalizes to new starting poses and end poses, assuming they are sensed with sufficient accuracy.
Together with the users being able to modify the fixture to their requirements, we thus assume that a variability of starting and placement conditions can easily be handled by the method.

On Earth, naturally, the system is exposed to gravity resulting in forces that have to be compensated for the robot to accurately track desired interaction wrenches at the end effector.
The system has thus been calibrated with and without the \gls{oru} (which has a mass of \SI{3}{\kilogram}) attached, with the aim of achieving a low residual joint torque.
These gravity effects are not present in space; furthermore, we assume the joints to be a close to ideal torque source thanks to their friction observers.
Overall, the system proved to be robust to small calibration errors which we believe to be important for space applications with many unknown variables.
We furthermore did not control the nullspace resulting from operating a $7$-\gls{dof} robotic arm in $6$-dimensional task space.
Future work should equip this \gls{dof} with a controller to avoid potential drift.

\subsection{Comparison to an Automated Assembly}
In the supplementary video, we show how our \gls{vf} framework can be used to perform the assembly automatically.
Note that besides the extended velocity controller detailed in \Cref{sec:teleop_sc}, an additional force progressively increasing to \SI{80}{\newton} was required to reliably mate the connectors.
This is a force higher than what was on average required by human operators (\Cref{fig:evaluation:objective_results}), suggesting that human users can, through their haptic experience, perform such task with less force.

Both approaches can also be combined: by \textit{autonomously} moving close to the manipulation location, where the human takes over in \textit{\Acrlong{sc}}.
We believe that this is a promising approach that should be researched further.
Not requiring complex models that are hard to validate, our framework would allow to automatically execute portions of a task that are easy to automate, relying on a human for parts where experience is required.

%%%%%%%%%%%%%%%%%%%%%%%%%%%%%%%%%%%%%%%%%%%%%%%%%%%%%
\section{Conclusion and Outlook}
\label{sec:conclusion}
%%%%%%%%%%%%%%%%%%%%%%%%%%%%%%%%%%%%%%%%%%%%%%%%%%%%%
We have proposed a framework for leveraging \Acrlong{sc} in in-orbit teleoperation scenarios with considerable round trip time delay of \SI{622 \pm 11.5}{\milli\second}, extended it with an augmented reality user interface and applied it to an in-space satellite servicing task.
An evaluation with four expert users showcases the usefulness of the approach.

In future work, to improve the \gls{ff} quality and, thus, operator's feeling of immersion, advanced approaches involving prescient energy-reflection \cite{panzirsch2026enhancing} should be integrated.
To further improve guidance quality, vision on the remote side should be used as in \cite{muehlbauer2024probabilistic}.
Finally, \textit{automated completion} where possible and transitions from and to manual guidance should be explored.

We additionally envision to extend our approach to the capturing phase of a satellite, thus being able to handle a full satellite servicing cycle.
Also, tasks requiring even higher precision such as in-orbit manufacturing of small satellite parts \cite{leutert2024ai,muehlbauer2025towards,freitag2025planning} should be integrated in our framework.

%%%%%%%%%%%%%%%%%%%%%%%%%%%%%%%%%%%%%%%%%%%%%%%%%%%%%
\appendix{}
\crefalias{section}{appendix}
\section*{Contents of the Supplementary Video}
\label{sec:appendix:video}
%%%%%%%%%%%%%%%%%%%%%%%%%%%%%%%%%%%%%%%%%%%%%%%%%%%%%
In this section, we give a brief overview of the supplementary video found under \video.

\subsection*{Introduction}
We give a short introduction of the problem, system and our proposed solution.

\subsection*{Fixture Modification}
\begin{figure}
\centering
\includegraphics[width=\linewidth]{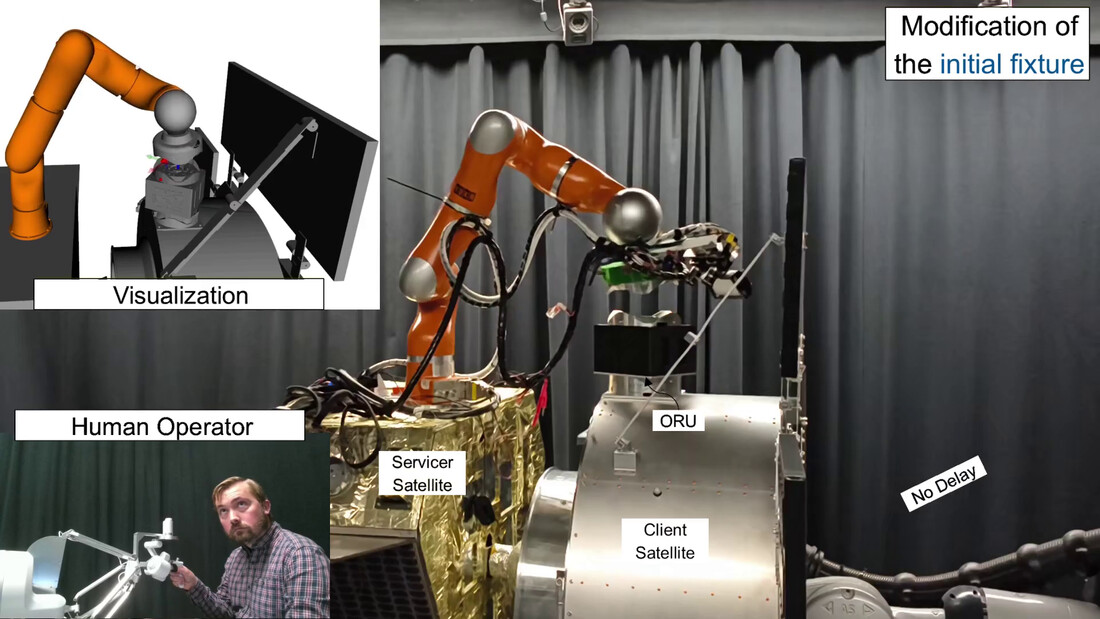}
\caption{\label{fig:appendix:modification}Screenshot of the fixture modification shown in the supplementary video. The operator with direct visual contact to the remote robot deforms an initial point (transparent coordinate system) on the original trajectory to a new desired via point (opaque coordinate system behind the end effector).}
\end{figure}
\begin{figure}
\centering
\includegraphics[width=\linewidth]{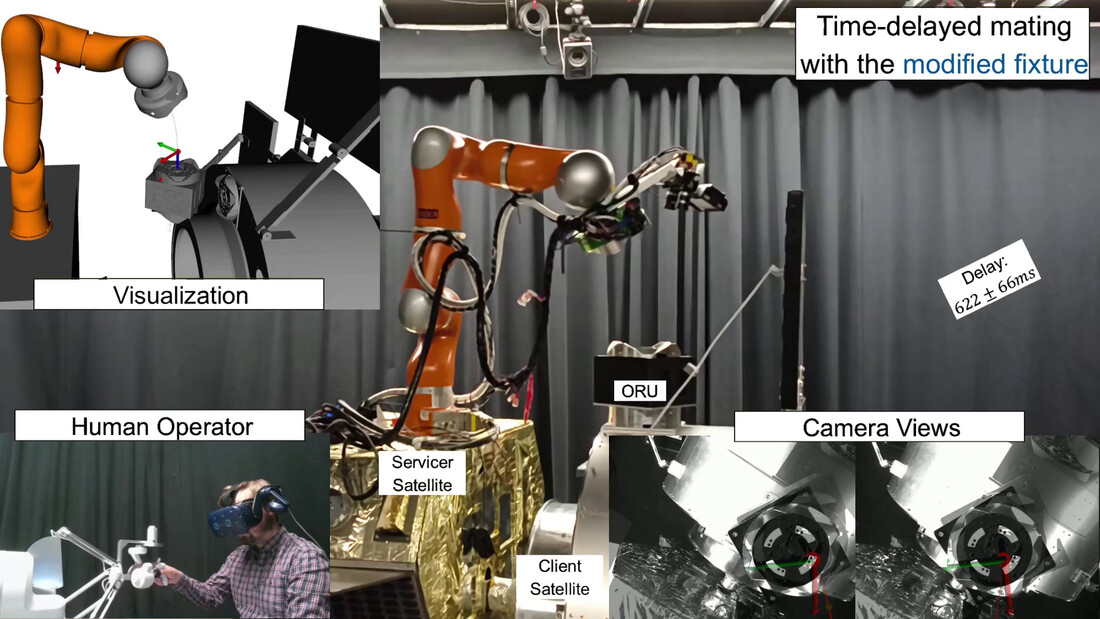}
\caption{\label{fig:appendix:teleop}Screenshot of the teleoperated manipulation with time delay. The operator is guided by the \gls{vf} modified previously.}
\end{figure}
Starting from an initial guide (\Cref{fig:teleop:fixture_init}), this part of the video shows how an approach using this \gls{vf} is suboptimal.
Next, the modification to an improved guide (\Cref{fig:teleop:fixture_adapted}) is demonstrated.
\Cref{fig:appendix:modification} shows a screenshot of the video from the modification, where a new via point is inserted, modifying a point from the original trajectory.
Finally, we execute the \gls{oru} assembly task with this updated \gls{vf} \textit{without} time delay.

\subsection*{Teleoperated Manipulation}
\Cref{fig:appendix:teleop} depicts the next chapter of the video, where the previously modified guide is used to teleoperate the remote robot \textit{with} time delay.
The operator receives instantaneous haptic feedback from the \glspl{vf} and \textit{delayed} haptic and video feedback from the remote side, allowing for a successful establishment of the connection to the \gls{oru}.

\subsection*{Automated Execution}
\begin{figure}
\centering
\includegraphics[width=\linewidth]{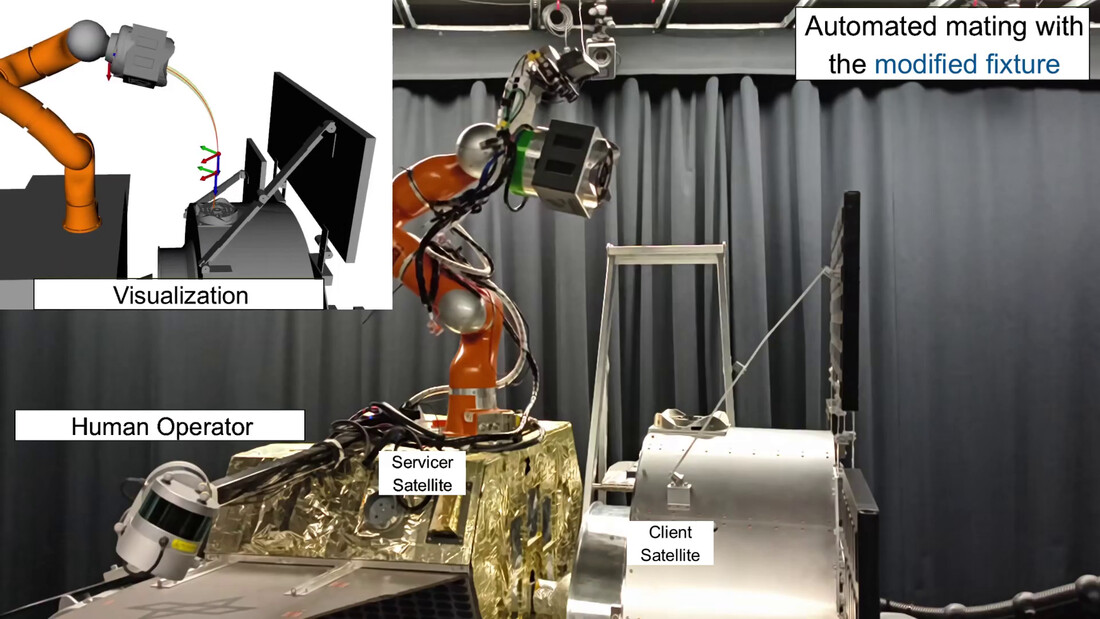}
\caption{\label{fig:appendix:automated}Screenshot of the automated execution of the modified \gls{vf}.}
\end{figure}
Next, we show the automated execution of the policy defined by the modified \gls{vf}.
A screenshot of the video, where the policy is executed with the \gls{oru} attached, is shown in \Cref{fig:appendix:automated}.

\subsection*{ORU Placement}
\begin{figure}
\centering
\includegraphics[width=\linewidth]{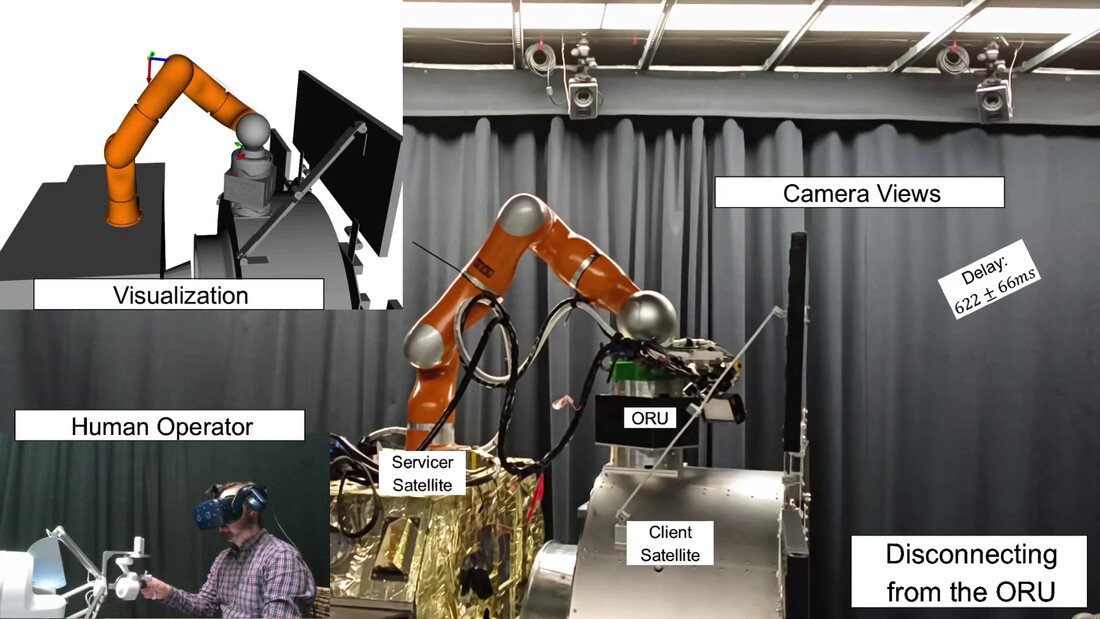}
\caption{\label{fig:appendix:teleop_place}Screenshot of the teleoperated placement of the \gls{oru}, guided by the modified \gls{vf}.}
\end{figure}
Finally, we show how the full system with time-delayed teleoperation aided by \glspl{vf} allows the operator to successfully dock the \gls{oru} to the target satellite.
Although not visualized in the video, force feedback was found to be crucial to safely exert the required force for successfully connecting the connectors of the \gls{oru}.

%%%%%%%%%%%%%%%%%%%%%%%%%%%%%%%%%%%%%%%%%%%%%%%%%%%%%%%%%%%%%%%%%%%%%%%%%%%%%%%%%%%%%%%%%%%%%%%%%%%%%%
\acknowledgements %updated spelling to be consistent across templates 
This work was partially funded by the DLR project ``ASPIRO''; the European Union’s Horizon Research and Innovation Program under Grant 101136067 (INVERSE).
We thank the DLR-Institute of Space Systems for providing us with a CAD model of the Eu:CROPIS satellite, which enabled us to build the realistic Client mock-up used in DLR's \gls{oos-sim} facility (see \Cref{fig:intro:overview}).
Claude Opus 5 / Fable 5 were used to create parts of the augmented reality visualization pipeline, the evaluation graphics and to proofread the manuscript.

%%%%%%%%%%%%%%%%%%%%%%%%%%%%%%%%%%%%%%%%%%%%%%%%%%%%%%%%%%%%%%%%%%%%%%%%%%%%%%%%%%%%%%%%%%%%%%%%%%%%%%
\bibliographystyle{IEEEtran}
\bibliography{literatur.bib}

%%%%%%%%%%%%%%%%%%%%%%%%%%%%%%%%%%%%%%%%%%%%%%%%%%%%%%%%%%%%%%%%%%%%%%%%%%%%%%%%%%%%%%%%%%%%%%%%%%%%%%
\thebiography
%% This biostyle allows you to insert your photo size 1in X 1.25in
\begin{biographywithpic}
{Maximilian Mühlbauer}{crop_muehlbauer_s.jpg}
received his B.Sc. and M.Sc. degrees in Mechanical Engineering respectively Robotics from the Technical University of Munich (TUM).
He is a research scientist in the department of Cognitive Robotics at the Institute of Robotics and Mechatronics at the German Aerospace Center (DLR) and a Ph.D. student at the Technical University of Munich.
His research focuses on probabilistic machine learning and control methods for human-robot collaboration with applications in space, medical and industrial robotics.
\end{biographywithpic}

\begin{biographywithpic}
{Michael Panzirsch}{crop_panzirsch.jpg}
received his diploma in mechanical engineering from the Technische Universität München in 2010. Since then he is with the Department for Analysis and Control of Advanced Robotic Systems of the German Aerospace Center (DLR) in Oberpfaffenhofen as a research associate. He finished his Ph.D. thesis on passivity-based multilateral control for delayed teleoperation at the Polytechnical University of Madrid (UPM) in October 2018. His main areas of research interests are teleoperation of robotic manipulators and mobile robots, haptics and healthcare robotics. Currently, he is working on topics as Haptic Augmentation, Model-Mediated Teleoperation and Shared Control.
\end{biographywithpic}

\begin{biographywithpic}
{Bernhard Brunner}{crop_brunner_s.jpg}
graduated in Computer Science from the TU Munich in 1989 and joined the DLR Institute of Robotics and Mechatronics in the same year. He was involved in all of the Institute's space robotics projects, starting with ROTEX 1993, where he provided the predictive graphical environment. In the last decade, he focused his research work on a high-level task-oriented programming system, which was used in most of the DLR's space and service robotics applications (e.g. ETS-VII, ROKVISS, Robutler, Justin, Kontur-2). He has a long-term experience in software engineering, developing distributed applications, and in real-time programming.
\end{biographywithpic}

\begin{biographywithpic}
{Roberto Lampariello}{crop_lampariello_s.jpg}
is researcher at the Robotics and Mechatronics Institute, German Aerospace Center (DLR), where he leads since 2017 the On-Orbit Servicing Operations and Validation Team. He received his B.S. degree in aerospace engineering from Southampton University in 1990, M.S. degree in aeroplane aerodynamics from Cranfield University in 1991, a specialization degree in aerospace engineering from the University of Rome “La Sapienza” in 1998 and a Ph.D. from the Technical University of Darmstadt in 2021. Since 2012 he lectures a course at the Technical University of Munich on on-orbit dynamics and robotics. His research interests include optimal control, robust control, dynamics and on-ground validation of space robotic systems, within OOS, ADR and ISAM activities.
\end{biographywithpic}

\begin{biographywithpic}
{Benedikt Pleintinger}{crop_pleintinger}
received his State-certified technical engineer in electronics in 2012 and in 2016 he received his B.Eng. in electronics from the University of Applied Science Munich. He joined the German Aerospace Center (DLR) in 2002, and the Institute of Robotics and Mechatronics in 2006 and became a member of the mechatronics department with focus on digital electronics and mechatronic system integration. He was involved in inventing of the five fingered DLR/HIT Hand II, and the mechatronic system of the humanoid walking robot TORO. As a member of the Modular Dexterous robots (MODEX) Lab he was responsible for the electrical and mechanical setup of the ISS-to-ground telerobotics experiments within METERON SUPVIS Justin.
\end{biographywithpic}

\begin{biographywithpic}
{Thomas Hulin}{crop_hulin.png}
received his Dipl.-Ing. degree in electrical engineering from the Technical University of Munich (TUM) in 2003, and the Dr.-Ing. degree in mechanical engineering from the Leibniz University of Hannover (LUH) in 2017. He joined the Institute of Robotics and Mechatronics at the German Aerospace Center (DLR) in 2003 as a research associate and heads the Telemanipulation Research Group since 2020. His research interests include haptics (control, devices, and algorithms), telerobotics, physical human-robot interaction, robot visualization, augmented reality, and skill transfer.
\end{biographywithpic}

\begin{biographywithpic}
{Freek Stulp}{crop_stulp.png}
received the doctorate degree in computer science from the Technical University of Munich, Munich, Germany, in 2007. He is currently the Head of the Department of Cognitive Robotics, Institute of Robotics and Mechatronics, German Aerospace Center. Previously, he was an Assistant Professor with the École Nationale Supérieure de Techniques Avancées.
\end{biographywithpic}

\begin{biographywithpic}
{Alin Albu-Schäffer}{crop_albu_schaeffer_s.jpg}
received his M.S. in electrical engineering from the Technical University of Timisoara, Romania in 1993 and his Ph.D. in automatic control from the Technical University of Munich in 2002. Since 2012 he is the head of the Institute of Robotics and Mechatronics at the German Aerospace Center (DLR). Moreover, he is a professor at the Technical University of Munich, holding the Chair for "Sensor Based Robotic Systems and Intelligent Assistance Systems" at the School of Computation, Information and Technology. His personal research interests include robot design, modeling and control, nonlinear control, flexible joint and variable compliance robots, impedance and force control, physical human-robot interaction, bio-inspired robot design and control. He received several awards, including the IEEE King-Sun Fu Best Paper Award of the Transactions on Robotics in 2012 and 2014; several ICRA and IROS Best Paper Awards as well as the DLR Science Award. He was strongly involved in the development of the DLR light-weight robot and its commercialization through technology transfer to KUKA. He is the coordinator of euROBIN, the European network of excellence on intelligent robotics, IEEE Fellow and RAS-member.
\end{biographywithpic}

\begin{biographywithpic}
{João Silvério}{crop_silverio_s.jpg}
is a senior researcher and group leader at the German Aerospace Center (DLR) in Munich, where he leads the Interactive Skill Learning group since 2022. He received a PhD in Robotics from the Italian Institute of Technology (IIT), Genoa, in 2017. From 2017 to 2019, he was a postdoctoral researcher at IIT, and from 2019 to 2022, he held a postdoctoral position at the Idiap Research Institute in Martigny, Switzerland. His research focuses on machine learning for robotics, with particular interest in learning for control, imitation learning, and reinforcement learning.
\end{biographywithpic}

\end{document}